%% file: main.tex
\documentclass[10pt,twocolumn,letterpaper]{article}

\usepackage[pagenumbers]{cvpr} 
\usepackage{booktabs}
\usepackage{multirow}
\usepackage{xcolor}
\usepackage{colortbl}
\usepackage{tabularx}

\input{preamble}
\definecolor{cvprblue}{rgb}{0.21,0.49,0.74}
\definecolor{pruninggray}{gray}{0.90}

\usepackage[pagebackref,breaklinks,colorlinks,allcolors=cvprblue]{hyperref}

\def\confName{CVPR}
\def\confYear{2027}

\title{AnomalyPruning: Crop-Adaptive and Attention-Distilled Token Pruning for Industrial Anomaly Detection with Large Multimodal Models}
\author{
Tianyi Ma\(^{*}\)\quad
Xinyi Xu\(^{*}\) \quad
Xurui Li\quad
Dayou Huang\quad
Yu Zhou\(^{\dagger}\) \\[0.5em]
School of Electronic Information and Communications, Huazhong University of Science and Technology\\
{\tt\small \{tianyima, xinyixv, xrli\_plus, dayouhuang1, yuzhou\}@hust.edu.cn}
}

\begin{document}
\maketitle
\input{sec/0_abstract}
\input{sec/1_intro}
\input{sec/2_related_work}

\input{sec/3_method}
\input{sec/4_experiment}
\input{sec/5_conclusion}
\input{sec/6_LLM_Usage_Statement}

{
{
    \small
    \bibliographystyle{unsrt}
    \bibliography{main}
}
}
\input{sec/7_suppl}


\end{document}

%% file: preamble.tex
\usepackage{cuted} 

\usepackage{currfile} 

\usepackage{caption} 

%% file: sec/0_abstract.tex
\begin{abstract}
Large multimodal models for industrial anomaly detection use high-resolution multi-crop inputs to capture global structure and local details.
However, the additional visual tokens substantially increase computational cost.
Existing pruning methods exploit relationships among visual tokens or LLM attention.
Yet uniform pruning across crops may discard anomaly evidence, and shallow attention can be affected by positional bias.
We propose AnomalyPruning, a two-stage visual token pruning framework that consists of pre-LLM redundancy reduction and task-relevant token selection within the LLM.
First, we introduce Redundancy-Aware Budget Allocation, which estimates the redundancy of each crop. Based on the redundancy of each crop, we adaptively allocate token budgets across crops for pre-LLM pruning.
Second, Attention-Distilled Token Pruning trains a lightweight shallow branch to predict deep-layer text-to-vision attention, enabling accurate task-relevant selection at the shallow layer.
Experiments with LLaVA-OneVision-7B on MVTec AD and MMAD demonstrate an improved trade-off between classification accuracy and latency. At a 70\% target pruning ratio, AnomalyPruning achieves 91.01\% accuracy on MVTec AD, only 0.17 percentage points below the unpruned model, while reducing latency by 67.63\%. On MMAD, it increases accuracy from 60.85\% to 62.02\% and reduces latency by 64.21\%.
Code is available at \href{https://github.com/HUST-SLOW/AnomalyPruning}{https://github.com/HUST-SLOW/AnomalyPruning}.
\end{abstract}

%% file: sec/1_intro.tex
\section{Introduction}
\label{sec:intro}

\renewcommand{\thefootnote}{}
\footnotetext[0]{$*$ Contributed Equally. $\dagger$ Corresponding Author.}
\renewcommand{\thefootnote}{\arabic{footnote}}

\begin{figure}[t] 
    \centering

    \includegraphics[width=\linewidth]{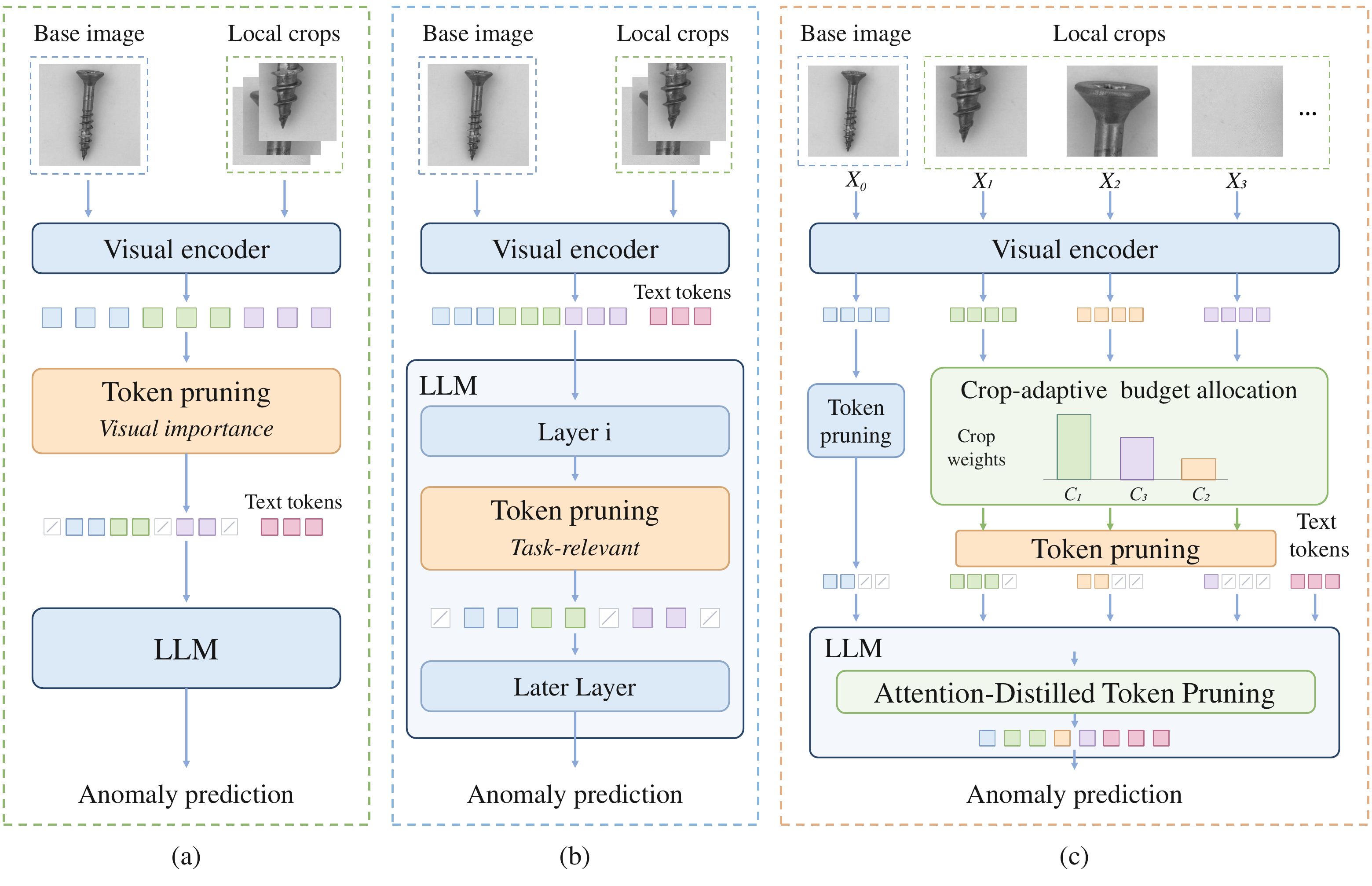}
    \vspace{-0.8cm}
    \caption{Comparison of visual token pruning paradigms. (a) Pre-LLM pruning visual tokens according to visual importance. (b) In-LLM pruning uses multimodal interaction signals to select task-relevant tokens. (c) AnomalyPruning combines crop-adaptive pre-LLM pruning with attention-distilled in-LLM pruning. The pre-LLM pruning budget for local crops is adaptively adjusted according to their visual redundancy. Subsequently, the distilled text-to-vision attention guides pruning within the LLM.}
    \label{fig1}
        \vspace{-0.6cm}
\end{figure}
Industrial anomaly detection~\cite{li2024musc,ma2026anocalib,cao2025personalizing,luo2025inp,li2025muscv2zeroshotmultimodalindustrial} aims to identify anomalies that deviate from normal appearance and is an essential component of automated visual inspection. In recent years, large multimodal models (LMMs) have offered a new approach to this task through their visual perception and language reasoning capabilities. Formulated as a VQA task, these models can answer natural-language questions about anomaly presence, anomaly attributes, and causes~\cite{gu2024anomalygpt,li2025triad}. However, industrial anomalies often occupy small regions and appear as subtle changes in texture or structure, requiring detailed visual evidence for recognition. 
To capture such evidence, methods including Triad~\cite{li2025triad} and AG-VAS~\cite{qu2026agvas} build on multimodal backbones such as LLaVA-NeXT~\cite{liu2024llavanext}  and LLaVA-OneVision~\cite{li2024llava}, which combine a global base image with multiple local crops to preserve both global context and fine-grained information. However, this multi-crop representation introduces substantial visual redundancy and increases LLM inference costs, motivating effective visual sequence pruning that preserves anomaly evidence.

Existing methods~\cite{huang2025hires,alvar2025divprune,wu2025marc} primarily reduce visual computation through pruning before or within the LLM. Fig.~\ref{fig1}(a) illustrates the pre-LLM pruning paradigm, which reduces the input sequence according to visual importance so that all subsequent LLM layers process fewer visual tokens. For example, VisionZip~\cite{yang2025visionzip} selects representative tokens using visual-encoder attention and aggregates redundant information based on feature similarity. However, by examining industrial images and their local crops, we observe substantial variation in anomaly evidence and visual redundancy across crops. Some crops contain only highly redundant background information unrelated to anomalies, whereas others contain rich anomalous details. Consequently, applying a uniform retention budget across crops and selecting tokens solely by visual importance may over-prune crops containing critical anomaly details, leading to the loss of anomaly evidence. Fig.~\ref{fig1}(b) illustrates the in-LLM pruning paradigm, which selects visual tokens using task-related information arising from text–image interaction. FastV~\cite{chen2024fastv} removes low-importance tokens using shallow text-to-vision attention, whereas PyramidDrop~\cite{xing2024pyramiddrop} progressively shortens the visual sequence as network depth increases. However, shallow text-to-vision attention is constrained by insufficient multimodal interaction and is susceptible to positional bias, limiting its reliability in estimating the relevance of anomalous regions to the inspection question~\cite{zhang2025beyond}. Although delaying pruning to deeper layers provides richer semantic information, discarded tokens have already incurred computation in preceding layers, limiting inference acceleration.

Based on these observations, efficient visual token pruning for industrial anomaly detection with large multimodal models must address two key challenges: adapting retention budgets to content differences across crops to reduce the loss of anomaly evidence, and obtaining reliable task-relevance estimates at a shallow LLM layer to remove irrelevant tokens early and reduce computational cost. Therefore, we propose AnomalyPruning, a two-stage visual token pruning framework for industrial anomaly detection. As illustrated in Fig.~\ref{fig1}(c), it combines pre-LLM pruning with task-relevant pruning within the LLM while preserving the model's VQA interface. Redundancy-Aware Budget Allocation adapts crop retention budgets to visual redundancy to reduce the loss of anomaly evidence. Attention-Distilled Token Pruning attaches a lightweight Transformer branch to a shallow LLM layer. Through self-distillation, the branch learns to predict deep-layer text-to-vision attention. Its predictions provide reliable task-relevance estimates for early removal of irrelevant tokens. We evaluate AnomalyPruning on MVTec AD and MMAD. At 90\% pruning, it improves accuracy over the strongest compared pruning baselines by 4.58\% and 1.54\% , respectively, while achieving lower latency than these baselines.

Our contributions are summarized as follows:
\begin{itemize}
    \item  We propose AnomalyPruning, a visual token pruning framework tailored to industrial anomaly detection with MLLMs. It reduces inference latency while preserving anomaly-related visual evidence and maintaining high classification accuracy.

    \item We integrate Redundancy-Aware Budget Allocation and Attention-Distilled Token Pruning into AnomalyPruning to preserve anomaly-related visual evidence and improve inference efficiency in MLLM-based industrial anomaly detection.
    
    \item Our AnomalyPruning improves ACC over the strongest compared pruning baselines by 4.58\% on MVTec AD and 1.54\% on MMAD at 90\% pruning. It also achieves lower latency than these baselines on both datasets.
\end{itemize}

%% file: sec/2_related_work.tex
\section{Related Work}
\label{sec:related}

\noindent\textbf{Multimodal Models for Industrial Anomaly Detection.}
In recent years, methods based on large multimodal models (LMMs) have emerged as an important paradigm for industrial anomaly detection~\cite{cao2025adaclip,cao2023segment,liao2024coft,qu2024vcp,qu2025bayesian,wang2026differad}. These methods typically formulate anomaly recognition as visual question answering (VQA), enabling anomaly detection, localization, and analysis through natural language. AnomalyGPT~\cite{gu2024anomalygpt} adapts a vision-language model using simulated anomaly data, an image decoder, and learnable prompts for anomaly detection and localization. Triad~\cite{li2025triad} introduces a visual tokenizer guided by vision experts and manufacturing process information to improve anomaly understanding. AG-VAS~\cite{qu2026agvas} employs semantic anchors and an anchor-guided mask decoder for zero-shot visual anomaly segmentation. AD-FM~\cite{liao2026adfm} combines multi-stage reasoning with fine-grained reward optimization to guide the progressive localization and analysis of anomalous regions.
Among these methods, Triad and AG-VAS build on high-resolution multimodal models such as LLaVA-NeXT~\cite{liu2024llavanext} and LLaVA-OneVision~\cite{li2024llava}, combining a base image with local crops to capture both global context and fine-grained anomaly cues. However, this multi-crop representation introduces numerous visual tokens, increasing LLM inference costs. To address this issue, we propose AnomalyPruning, a two-stage visual token pruning framework that reduces the inference cost of multi-crop inputs while preserving anomaly-related evidence and the model’s VQA interface.
 \begin{figure*}[t]
    \centering
    \includegraphics[width=\linewidth]{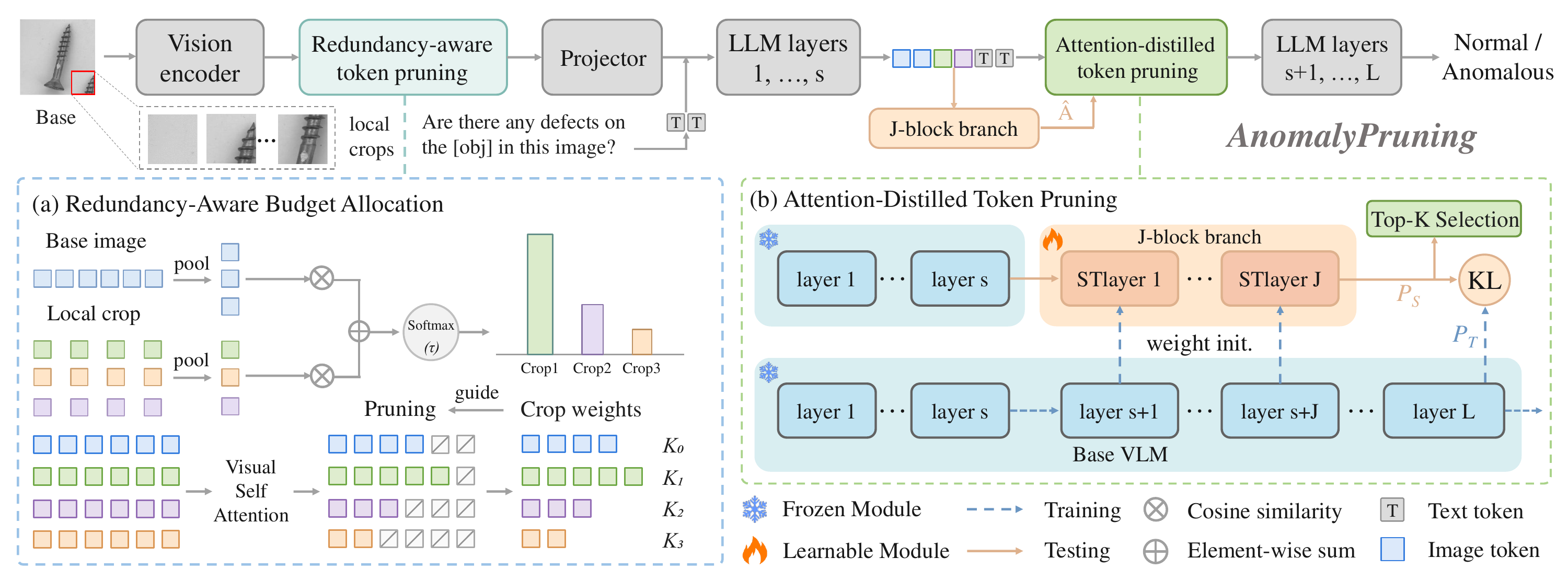}
\caption{Overview of AnomalyPruning. The two-stage visual token pruning framework that consists of pre-LLM redundancy reduction and task-relevant token selection within the LLM.  (a) Redundancy-Aware Budget Allocation assigns larger budgets to less redundant crops for visual-attention-guided token selection and feature merging before the LLM. (b) Attention-Distilled Token Pruning distills deep-layer text-to-vision attention from the frozen backbone into a lightweight $J$-block branch. The branch guides joint top-$k$ pruning across the base image and local crops at a shallow LLM layer.}
    \vspace{-0.5cm}
    \label{fig:fig2}
\end{figure*}

\noindent\textbf{Visual Token Pruning.}
Visual tokens are often highly redundant, and pruning them can shorten the visual sequence and accelerate LLM inference. Existing methods~\cite{endo2025feather,wang2025folder,liu2025meteor} mainly perform pruning either before or within the LLM.
Pre-LLM methods prune tokens based on visual redundancy. VisionZip~\cite{yang2025visionzip} selects representative tokens using visual attention and aggregates redundant features according to similarity. VisPruner~\cite{zhang2025beyond} instead combines multiple visual cues to reduce reliance on text-to-vision attention. However, visual criteria alone cannot reliably identify fine-grained anomaly evidence, while fixed budgets may over-prune crops containing anomalous details.
In-LLM methods exploit multimodal interactions for token selection. FastV~\cite{chen2024fastv} prunes tokens based on shallow text-to-vision attention, which can be unreliable due to insufficient multimodal interaction and positional bias. PyramidDrop~\cite{xing2024pyramiddrop} progressively shortens the visual sequence at deeper layers. However, discarded tokens have already been processed by preceding layers, limiting the acceleration achieved by deeper pruning.
To address these issues, we propose AnomalyPruning, a two-stage visual token pruning framework. It allocates retention budgets based on visual redundancy across local crops, preserving more tokens for crops containing anomalous details and reducing evidence loss caused by uniform allocation. It further self-distills deep text-to-vision attention into a shallow branch, enabling reliable early pruning while balancing anomaly preservation and inference efficiency.

%% file: sec/3_method.tex
\section{Preliminaries}
\label{sec:preliminary:en}

\noindent\textbf{Model Architecture.}
Given an RGB image $I\in\mathbb R^{3\times H\times W}$ and a textual query, LLaVA-OneVision~\cite{li2024llava} generates a response in two stages, where $H$ and $W$ denote image height and width.

\noindent\textbf{(i) Vision Encoding.}
LLaVA-OneVision selects a predefined crop grid based on the original image resolution and aspect ratio. It resizes the image while preserving its aspect ratio, pads it to the selected grid, and divides it into $n$ non-overlapping local crops of $H\times W$ pixels.
We also resize the full image to the same resolution to obtain a global base image. 
We denote $\mathbf X_v\in\mathbb R^{3\times H\times W}$, $v=0,\ldots,n$, with $v=0$ for the base image.
For each crop $\mathbf X_v$, we extract visual features using a shared SigLIP encoder $\mathcal E$ and map them into the LLM embedding space through a two-layer MLP projector $\mathcal P$:
\begin{equation}
\mathbf F_v=\mathcal E(\mathbf X_v),\qquad \mathbf Z_v=\mathcal P(\mathbf F_v),
\label{eq:crop-encoding:prelim-en}
\end{equation}
where $\mathbf F_v\in\mathbb R^{N\times d_{\mathrm V}}$ and $\mathbf Z_v\in\mathbb R^{N\times d}$ are visual and projected features. Here $N=729$, and $d_{\mathrm V}$ and $d$ are the encoder and LLM hidden dimensions. 
The projected local features are reassembled according to the crop grid, with image newline tokens inserted at row boundaries, and concatenated with the base image tokens to form $\mathbf{Z}_{\mathrm V}\in\mathbb{R}^{N_{\mathrm V}\times d}$. Newline tokens are preserved in both stages, excluded from pruning and token budgets.

\noindent\textbf{(ii) LLM Decoding.}
Given input text $\mathbf t$, the Qwen2 embedding layer $\mathcal E_{\mathrm T}$ maps $\mathbf t$ to $\mathbf Z_{\mathrm T}\in\mathbb R^{N_{\mathrm T}\times d}$. The visual and textual embeddings are concatenated in prompt order to obtain $\mathbf H^{(0)}=\operatorname{Concat}(\mathbf Z_{\mathrm V},\mathbf Z_{\mathrm T})\in\mathbb R^{(N_{\mathrm V}+N_{\mathrm T})\times d}$. Qwen2 processes $\mathbf H^{(0)}$ through $L$ decoder layers and generates the response autoregressively.
\section{Method}
\begin{figure*}[t]
    \centering
                        
    \begin{minipage}{0.48\linewidth}
        \centering
        \includegraphics[width=\linewidth]{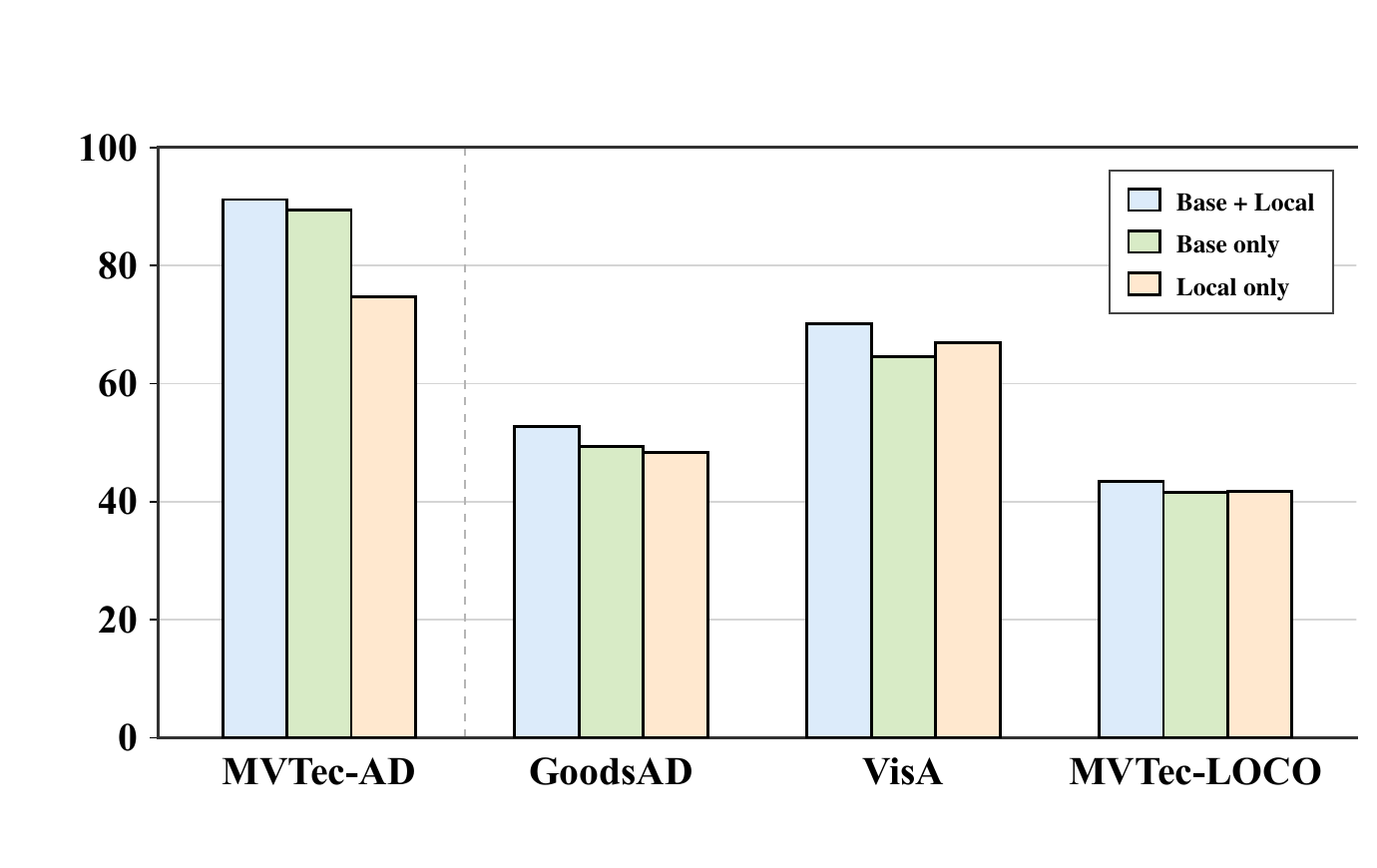}
        \vspace{-1cm}
        \caption{Complementary contributions of the global base image (Base) and local crops (Local). We report image-level classification accuracy (ACC, \%) for three input configurations on MVTec AD, GoodsAD, VisA, and MVTec LOCO.}
        \label{fig:fig3}

    \end{minipage}
    \hfill
    \begin{minipage}{0.48\linewidth}
        \centering
        \includegraphics[width=\linewidth]{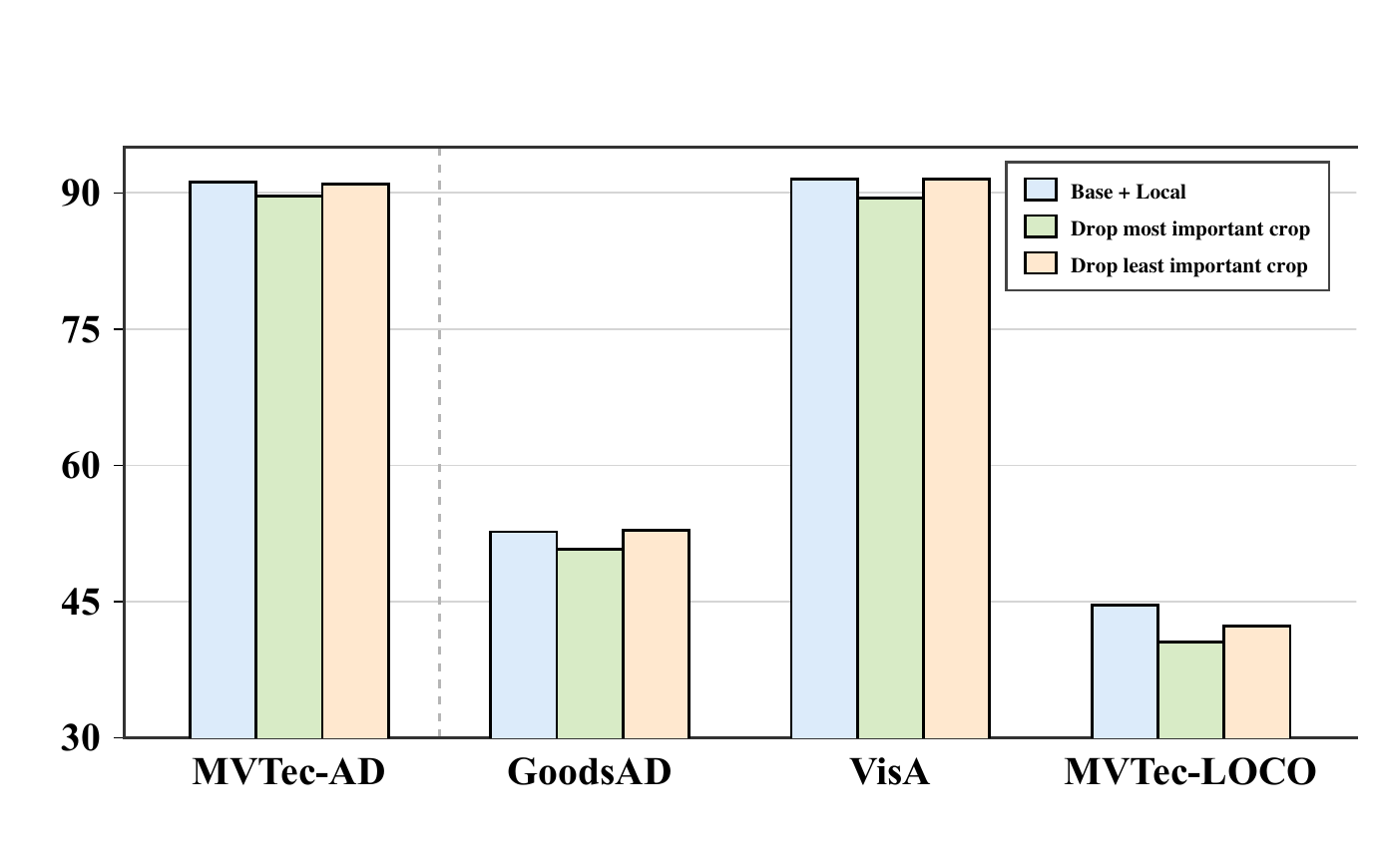}
                \vspace{-1cm}
 \caption{Unequal contributions of local crops. We report image-level classification accuracy (ACC, \%) on MVTec AD, GoodsAD, VisA, and MVTec LOCO. Starting from the base image and all local crops, we remove all tokens from the local crop with either the highest or lowest RABA importance weight.}
        \label{fig:fig4}
    \end{minipage}
                    \vspace{-0.5cm}
\end{figure*}

\noindent\textbf{Overview.}
In Fig.~\ref{fig:fig2}, we present AnomalyPruning, a visual token pruning framework designed to accelerate inference with large multimodal models for industrial anomaly detection. In Sec.~\ref{sec:two-stage}, we introduce the Two-Stage Visual Token Pruning, which combines visual-importance-based token pruning before LLM input with query-guided pruning within the LLM. In Sec.~\ref{sec:Redundancy-Aware Budget Allocation}, we propose Redundancy-Aware Budget Allocation for the first stage, which adaptively allocates token retention budgets across local crops based on feature redundancy in local crops and their corresponding base image regions. In Sec.~\ref{sec:Attention-Distilled Token Pruning}, we propose Attention-Distilled Token Pruning, which is used for token selection in the second stage. We distill deep-layer text-to-vision attention into a lightweight Transformer branch inserted at a shallow LLM layer, enabling accurate query-guided pruning of visual tokens at this early stage. 
\subsection{Two-Stage Visual Token Pruning}
\label{sec:two-stage}

This section defines the two pruning operations in AnomalyPruning. Given the retention budgets \(K_v\) determined in Sec.~\ref{sec:Redundancy-Aware Budget Allocation}, the first stage selects and merges visual tokens before LLM input to construct the pruned sequence \(\widetilde{\mathbf Z}_{\mathrm V}\). The second stage uses the attention \(\widehat{\mathbf A}\) predicted in Sec.~\ref{sec:Attention-Distilled Token Pruning} to identify and remove task-irrelevant tokens at a shallow LLM layer.

\noindent\textbf{Visual token pruning before the LLM.}
Visual tokens often encode redundant information. Inspired by VisionZip~\cite{yang2025visionzip}, we select important tokens based on visual self-attention and merge the remaining tokens to reduce redundancy. Specifically, let $\mathbf A^{\mathrm V}_v\in\mathbb R^{H_{\mathrm V}\times N\times N}$ denote attention at encoder layer $\ell_a$, where $H_{\mathrm V}$ is the number of heads. The importance of token $i$ is computed as
\begin{equation}
a_{v,i}=\frac{1}{H_{\mathrm V}N}
\sum_{h=1}^{H_{\mathrm V}}\sum_{q=1}^{N}
\mathbf A^{\mathrm V}_v[h,q,i].
\label{eq:received-attention}
\end{equation}
With $\mathbf a_v=(a_{v,1},\ldots,a_{v,N})$, the important-token indices are $\mathcal D_v=\operatorname{TopK}(\mathbf a_v,D_v)$, where $\operatorname{TopK}$ returns the indices of the highest scores, and $D_v=\operatorname{round}(\eta K_v)$. We reserve $C_v=K_v-D_v$ as contextual tokens and order the  $K_v$ by their original spatial indices and select $C_v$ evenly spaced anchors, with index set $\mathcal C_v$.

We denote the index set of the remaining tokens by $\mathcal R_v$.
To compute their cosine similarities to $\mathcal C_v$, we average key vectors over attention heads. Let ${\mathbf k}_{v,i}\in\mathbb R^{d_{\mathrm K}}$ denote the resulting vector, where $d_{\mathrm K}$ is the head dimension. We assign each token to the most similar anchor within the same crop and add the mean of the assigned features to the anchor:
\begin{equation}
\begin{aligned}
\mathcal S_{v,a}
&=\left\{r\in\mathcal R_v\;\middle|\;
a=\underset{b\in\mathcal C_v}{\arg\max}\,
{\mathbf k}_{v,r}^{\top}{\mathbf k}_{v,b}
\right\},\\
\widetilde{\mathbf f}_{v,a}
&=\mathbf f_{v,a}
+\frac{1}{|\mathcal S_{v,a}|}
\sum_{r\in\mathcal S_{v,a}}\mathbf f_{v,r},
\end{aligned}
\label{eq:within-crop-merging}
\end{equation}
where $\mathcal S_{v,a}$ contains the indices assigned to anchor $a\in\mathcal C_v$. 

Let $\widetilde{\mathbf F}_v\in\mathbb R^{K_v\times d_{\mathrm V}}$ denote the retained visual features for crop $v$. The projector $\mathcal P$ maps these features to $\widetilde{\mathbf Z}_v=\mathcal P(\widetilde{\mathbf F}_v)\in\mathbb R^{K_v\times d}$. The projected features from all crops are assembled into the pruned visual sequence $\widetilde{\mathbf Z}_{\mathrm V}\in\mathbb R^{N'_{\mathrm V}\times d}$, where $N'_{\mathrm V}$ denotes the sequence length.
By preserving important visual features and merging the remaining tokens, this pruning stage reduces visual redundancy and the computational cost of subsequent LLM inference.

\noindent\textbf{Task-relevant pruning within the LLM.}
Pre-LLM pruning may retain information unrelated to the input question. Inspired by FastV~\cite{chen2024fastv}, we rank visual tokens using text-to-vision attention. We process $\widetilde{\mathbf Z}_{\mathrm V}$ and $\mathbf Z_{\mathrm T}$ through the first $s$ decoder layers to obtain hidden states $\mathbf H^{(s)}=
[\widetilde{\mathbf Z}_{\mathrm V}^{(s)};
 \mathbf Z_{\mathrm T}^{(s)}]\in\mathbb R^{(N'_{\mathrm V}+N_{\mathrm T})\times d}$. 
Let $\mathcal{V}$ denote the row indices of visual content tokens in $\widetilde{\mathbf{Z}}_{\mathrm V}$.
The predicted attention
$\widehat{\mathbf A}\in\mathbb R^{H_{\mathrm L}\times|\mathcal V|}$
from Sec.~\ref{sec:Attention-Distilled Token Pruning} has one row per LLM attention head
and columns indexed by $\mathcal V$.
We compute task-relevance scores and retain the $k$ highest-scoring tokens:
\begin{equation}
\begin{aligned}
\mathbf u&=\Pi(\widehat{\mathbf A})
\in\mathbb R^{1\times|\mathcal V|},\\
\mathcal I&=\operatorname{TopK}(\mathbf u,k).
\end{aligned}
\label{eq:task-selection}
\end{equation}
Where $\Pi$ averages over attention heads, and $\mathcal I$ denotes the set of indices of the $k$ highest-scoring visual tokens. For each sample, we select the top-k tokens based on the budget:
\begin{equation}
\widehat{\mathbf Z}_{\mathrm V}^{(s)}=\widetilde{\mathbf Z}_{\mathrm V}^{(s)}[\mathcal I ]
\end{equation}
and continue decoding with the truncated sequence $\widehat{\mathbf H}^{(s)}=
[\widehat{\mathbf Z}_{\mathrm V}^{(s)}; \mathbf Z_{\mathrm T}^{(s)}]$
in subsequent layers.

\begin{figure*}[t]
    \centering
    \begin{minipage}{0.48\linewidth}
        \centering

        \includegraphics[width=\linewidth]{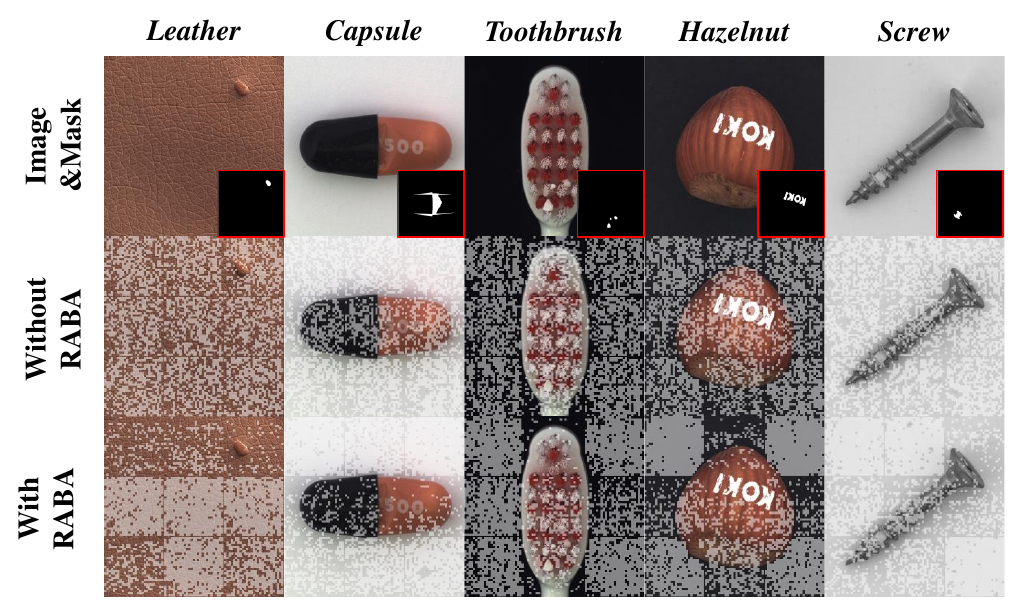}
                        \vspace{-0.6cm}
        \caption{Visualization of token pruning on MVTec AD with and without Redundancy-Aware Budget Allocation (RABA). The lower-right insets in the top row show the ground-truth. Gray regions indicate tokens removed at a pruning ratio of 50\%.}
        \label{fig:fig5}
        \vspace{-0.6cm}
    \end{minipage}
    \hfill
    \begin{minipage}{0.48\linewidth}
        \centering

        \includegraphics[width=\linewidth]{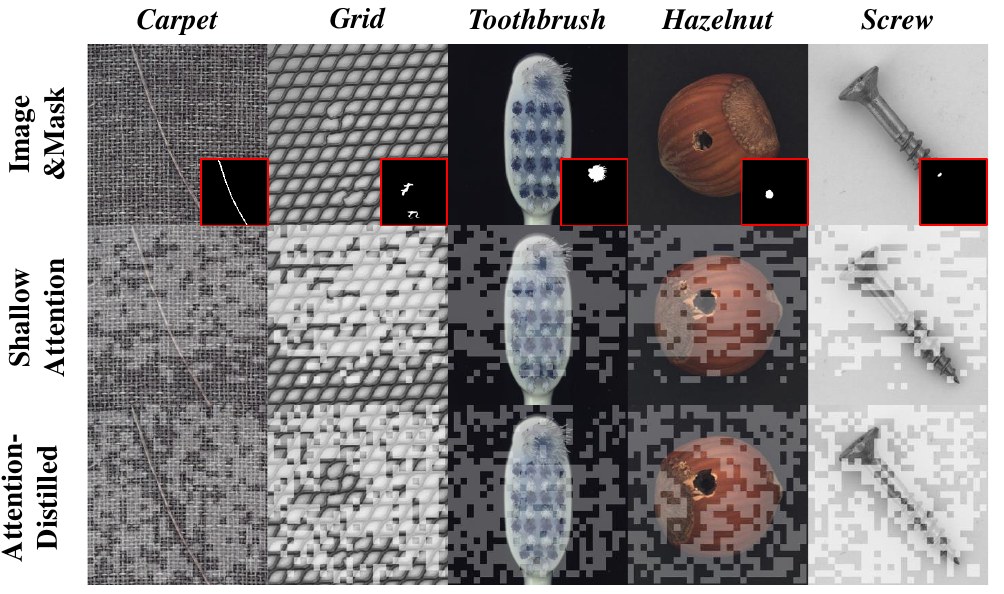}
                        \vspace{-0.6cm}
        \caption{Visualization of token pruning on MVTec AD using FastV's shallow attention and our distilled attention. The lower-right insets in the top row show the ground-truth. Gray regions indicate tokens removed at a pruning ratio of 50\%.}
        \label{fig:fig6}
        \vspace{-0.6cm}
    \end{minipage}
\end{figure*}
\subsection{Redundancy-Aware Budget Allocation}
\label{sec:Redundancy-Aware Budget Allocation}

Pre-LLM retention budgets $K_v$ should account for the information provided by different local crops. 
As shown in Fig.~\ref{fig:fig3}, local crops lack global context for semantic understanding. Their fine-grained details nevertheless complement the base image. Fig.~\ref{fig:fig4} shows that crops contribute differently to model predictions. Uniform budgets may therefore over-prune crops containing critical anomaly evidence.
To address this issue, we propose Redundancy-Aware Budget Allocation. Specifically, we compute internal feature consistency within each local crop and its corresponding base image region, then combine these two estimates as a proxy for visual redundancy. Under a fixed total budget, less redundant crops receive larger retention budgets. This helps preserve anomaly-related local details.

For crop $c$, let $\Omega_c$ denote the positions of its corresponding region in the base image. We L2-normalize the features within the crop and the corresponding base image region before averaging, obtaining mean features $\bar{\mathbf{f}}_c^{L}$ and $\bar{\mathbf{f}}_c^{G}$, respectively. Using cosine similarity $\cos(\cdot,\cdot)$, we define a redundancy proxy based on internal feature consistency at these two resolutions as
\begin{equation}
R_c = \frac{1}{N}\sum_{i=1}^{N} \operatorname{cos}\!\left(\mathbf f_{c,i},\bar{\mathbf f}_c^{\mathrm L}\right) + \frac{1}{|\Omega_c|}\sum_{i\in\Omega_c} \operatorname{cos}\!\left(\mathbf f_{0,i},\bar{\mathbf f}_c^{\mathrm G}\right).
\label{eq:regional-redundancy}
\end{equation}
To allocate crop budgets, we define a target pruning ratio $\rho_v=\lambda\rho$ for both the base image and the local crops:
\begin{equation}
K_0=\left\lceil N(1-\rho_v)\right\rceil,
\qquad
B=\left\lceil nN(1-\rho_v)\right\rceil.
\label{eq:group-content-budgets}
\end{equation}
Where $K_0$ denotes the number of tokens retained for the base image, and $B$ denotes the total number of tokens retained across all local crops. We then convert the redundancy scores into crop importance weights $p_c$ as
\begin{equation}
p_c=\frac{\exp(-R_c/\tau)}
{\sum_{j=1}^{n}\exp(-R_j/\tau)},
\label{eq:crop-allocation-weights}
\end{equation}
where $\tau>0$ controls the sensitivity to redundancy. Lower feature consistency yields a lower $R_c$ and a higher importance weight $p_c$.

We reserve a minimum of $k_{\min}$ tokens per crop and allocate the remaining budget in proportion to $p_c$, with at most $N$ tokens per crop. For $nk_{\min}\leq B\leq nN$, the continuous budgets are
\begin{equation}
\widehat K_c = k_{\min} + \min\{\gamma p_c,\,N-k_{\min}\}, 
\qquad \sum_{c=1}^{n}\widehat K_c = B,
\label{eq:bounded-crop-allocation}
\end{equation}
Here, $\gamma$ is chosen to satisfy $\sum_{c=1}^{n}\hat K_c=B$.
When no crop reaches the upper bound $N$, $\gamma=B-nk_{\min}$. We obtain integer budgets by setting $K_c=\lfloor\hat K_c\rfloor$ and assigning the remaining $B-\sum_c K_c$ tokens to crops with the largest fractional remainders, one token per crop. This ensures $\sum_c K_c=B$ and $k_{\min}\le K_c\le N$. The resulting base image budget \(K_0\) and crop budgets \(\{K_c\}_{c=1}^{n}\) are used by the selection and merging operations in Sec.~\ref{sec:two-stage} to construct \(\widetilde{\mathbf Z}_{\mathrm V}\), which is then passed to the second pruning stage.

RABA adapts crop retention budgets according to feature consistency at both resolutions. In the examples shown in Fig.~\ref{fig:fig5}, this allocation retains more tokens around anomalies, illustrating its potential to preserve anomaly-related details during pruning. Since feature consistency does not directly measure anomalousness, complex normal textures may also receive larger budgets, while crops containing small anomalies may remain highly consistent.

\subsection{Attention-Distilled Token Pruning}
\label{sec:Attention-Distilled Token Pruning}

The first stage in Sec.~\ref{sec:two-stage} reduces visual redundancy, but the retained tokens may still contain information unrelated to the inspection question. The second stage therefore requires reliable text-to-vision attention to rank these retained tokens. However, shallow attention is limited by insufficient multimodal interaction, whereas obtaining deep-layer attention requires processing the preceding layers. We propose ADTP, which uses attention self-distillation to transfer deep-layer attention to a lightweight shallow branch for early token selection.

\noindent We attach a Transformer branch comprising $J$ blocks after backbone decoder layer $s$, initialized with independent copies of backbone blocks $s+1,\ldots,s+J$. The first $J-1$ blocks run in full. The last block applies its input RMSNorm and query and key projections with rotary position encoding to compute attention at the final input prompt position.

During distillation, both teacher and student use the same unpruned multimodal input, assembled from $\mathbf Z_{\mathrm V}$ and $\mathbf Z_{\mathrm T}$, with no token selection or merging. The frozen backbone computes $\mathbf H_{\mathrm{full}}^{(s)}\in\mathbb R^{(N_{\mathrm V}+N_{\mathrm T})\times d}$, which is passed to the student branch and continued through the backbone to obtain teacher attention at layer $\ell_t=L$, the final backbone layer. Both paths preserve the input token order, position IDs, and sequence length. Let $\mathcal V_{\mathrm{full}}$ index the visual content tokens in $\mathbf Z_{\mathrm V}$. Teacher and student attention columns therefore correspond to the same tokens, allowing direct supervision without token remapping.
Both paths use the query at the final input prompt position and apply softmax over all input keys in each head. Restricting the resulting attention to $\mathcal V_{\mathrm{full}}$ gives $\mathbf A^{\mathrm T},\mathbf A^{\mathrm S}\in\mathbb R^{H_{\mathrm L}\times|\mathcal V_{\mathrm{full}}|}$. For each $i\in\mathcal V_{\mathrm{full}}$, we average over heads using $\Pi$ and normalize jointly over base-image and local tokens:
\begin{equation}
p_x(i)=
\frac{[\Pi(\mathbf A^x)]_i}
{\sum_{j\in\mathcal V_{\mathrm{full}}}
[\Pi(\mathbf A^x)]_j},
\qquad x\in\{\mathrm T,\mathrm S\}.
\label{eq:distillation-targets}
\end{equation}
We minimize the KL divergence between the aligned teacher and student distributions:
\begin{equation}
\mathcal L_{\mathrm{KD}}
=
\sum_{i\in\mathcal V_{\mathrm{full}}}
p_{\mathrm T}(i)
\log\frac{p_{\mathrm T}(i)}{p_{\mathrm S}(i)}.
\label{eq:attention-distillation-loss}
\end{equation}
Only the active branch parameters are updated; the backbone states and teacher targets are detached from gradient computation.

\noindent\textbf{Inference.}
Given the target pruning ratio $\rho$ and stage-allocation parameter $\lambda$, pre-LLM pruning uses the budgets in Sec.~3.2 to construct $\widetilde{\mathbf Z}_{\mathrm V}$. The branch now receives $\mathbf H^{(s)}\in\mathbb R^{(N'_{\mathrm V}+N_{\mathrm T})\times d}$ from this pruned input. It predicts $\widehat{\mathbf A}\in\mathbb R^{H_{\mathrm L}\times|\mathcal V|}$ directly over the retained and merged visual tokens, where $\mathcal V$ is the visual content-token index set defined in Sec.~3.1 and $|\mathcal V|=K_0+B$. The teacher is not evaluated during inference. Equation~\eqref{eq:task-selection} then jointly selects
\begin{equation}
k=
\left\lceil N(1-\rho)\right\rceil
+
\left\lceil nN(1-\rho)\right\rceil
\label{eq:two-stage-retention-budget}
\end{equation}
visual content tokens across the base image and local crops. The two stages remove nominal fractions $\lambda\rho$ and $(1-\lambda)\rho$ of the original $(n+1)N$ visual content tokens, respectively. Thus, $\lambda$ controls stage allocation while $\rho$ determines the retained count after layer $s$, up to integer rounding. Separate rounding determines only the total count $k$; selection remains joint across the base image and local crops.

As shown in Fig.~\ref{fig:fig6}, the predicted attention concentrates more strongly on regions relevant to the inspection question than FastV's shallow attention. Pruning guided by these scores retains more tokens covering the anomaly, preserving visual evidence for the LLM to interpret the anomaly.

%% file: sec/4_experiment.tex
\section{Experiment}
\label{sec:Experiment}

\subsection{Experimental Settings}
\label{sec:experimental_settings}

\noindent\textbf{Implementation Details. }In this paper, we use LLaVA-OneVision-7B~\cite{li2024llava} as our primary backbone. We follow the AnyRes preprocessing pipeline, selecting a crop grid based on the original image dimensions and generating local crops accordingly. Each crop and the base image are then resized to $384\times384$ pixels before being fed into the model. All efficiency measurements are conducted on an NVIDIA A100 GPU.
We evaluate target pruning ratios $\rho\in\{0.5,0.7,0.9\}$. Visual features and self-attention weights are extracted from the 21st SigLIP~\cite{tschannen2025siglip} layer ($\ell_a=21$) for redundancy estimation and token importance scoring, respectively. We set the important-token fraction to $\eta=54/64=0.84375$, the crop-allocation temperature to $\tau=0.05$, and the minimum retention budget to $k_{\min}=4$ tokens per crop. For attention distillation, we use $s=2$, $J=3$,  initializing the branch from backbone blocks 3--5. We set the stage-allocation parameter $\lambda=0.7$. We train the predictor for 1 epoch using AdamW with a learning rate of $5\times10^{-5}$.

\noindent\textbf{Datasets.}
We study image-level anomaly classification on MVTec AD~\cite{bergmann2019mvtec} and MMAD~\cite{jiang2025mmad}.
MVTec AD covers 15 categories with 1,725 test images and MMAD benchmark contains 8,366 industrial images across 38 categories and 39,672 multiple-choice questions. We train the attention prediction branch on the VisA~\cite{zou2022spot} subset of MMAD. We evaluate on MVTec AD and the remaining MMAD subsets, excluding VisA. All methods use the same evaluation images and prompts.

\noindent\textbf{Evaluation Metrics.}
For classification performance, we report four metrics: accuracy (ACC), accuracy retention relative to the unpruned backbone (Ratio), balanced accuracy (BACC), and F1 score. For efficiency, we report two metrics: latency (mean time to first token, ms/image) and Post-Prefill KV Cache (MiB).

\begin{table*}[!t]
    \centering
\setlength{\tabcolsep}{3.2pt}
\renewcommand{\arraystretch}{1.08}
\scriptsize

    \caption{
        Comparison of token pruning methods on LLaVA-OV.
        ACC, Ratio, BACC, and F1 are reported in percentages. 
        Lat. denotes mean latency (ms/image),
        including pruning overhead.
        KV Cache denotes Post-Prefill KV Cache (MiB). Due to constraints in its pruning scheme, PyramidDrop cannot achieve a 90\% pruning ratio under our evaluation setting, and the corresponding results are marked as ``--''. For each metric, the best result is shown in bold and the second-best result is underlined.
    }
    \label{tab:main_results}

    \begin{tabular*}{\textwidth}
        {@{\extracolsep{\fill}}l*{12}{c}@{}}
        \toprule

        \multirow{2}{*}{\textbf{Method}}
        & \multicolumn{6}{c}{\textbf{MVTec AD~\cite{bergmann2019mvtec}}}
        & \multicolumn{6}{c}{\textbf{MMAD~\cite{jiang2025mmad}}} \\

        \cmidrule(lr){2-7}
        \cmidrule(lr){8-13}

        & ACC $\uparrow$
        & Ratio $\uparrow$
        & BACC $\uparrow$
        & F1 $\uparrow$
        & Lat.\ $\downarrow$
        & KV Cache.\ $\downarrow$
        & ACC $\uparrow$
        & Ratio $\uparrow$
        & BACC $\uparrow$
        & F1 $\uparrow$
        & Lat.\ $\downarrow$
        & KV Cache.\ $\downarrow$ \\

        \midrule

        \rowcolor{pruninggray}
        \multicolumn{13}{c}{\textit{Unpruned baseline}} \\

        LLaVA-OV~\cite{li2024llava}
        & 91.18 & 100 & 87.02 & 94.09 & 910.31 & 392.52
        & 60.85 & 100 & 67.98 & 55.80 & 953.86 & 406.33 \\

        \midrule

        \rowcolor{pruninggray}
        \multicolumn{13}{c}{\textit{Pruning rate: 50\%}} \\

        FastV~\cite{chen2024fastv}
        & 88.64 & 97.21 & 85.73 & 92.00 & 873.42 & 392.52
        & 57.00 & 93.67 & 65.32 & 48.29 & 905.50 & 406.33 \\
        
        VisionZip~\cite{yang2025visionzip}
        & 88.35 & 96.89 & 80.97 & 92.40 & 505.79 & 197.64
        & \underline{62.17} & \underline{102.17} & 66.61 & \underline{58.78} & 526.95 & 204.75 \\
        
        AnchorPrune~\cite{oh2026anchorprune}
        & 86.96 & 95.37 & 77.46 & 91.65 & 1027.78 & 197.64
        & 61.94 & 101.79 & 67.94 & \textbf{59.10} & 1055.86 & 204.75 \\

        SparseVLM~\cite{zhang2024sparsevlm}
        & \underline{89.51} & \underline{98.17} & 82.84 & \underline{93.12} & \underline{492.65} & 197.59
        & 61.11 & 100.43 & \underline{68.03} & 56.50 & 522.23 & 204.83 \\

        CLSE~\cite{chen2026spectral}
        & 89.45 & 98.10 & \underline{85.76} & 92.84 & 528.75& 190.45
        & 57.93 & 95.20 & 65.95 & 50.21 & 556.11 & 197.31 \\

        PriorTR~\cite{chen2026accelerating}
        & 89.10 & 97.72 & 85.68 & 92.39 & 501.05 & \underline{182.68}
        & 56.77 & 93.29 & 65.13 & 47.90 & 519.88 & \underline{189.27} \\

        PyramidDrop~\cite{xing2024pyramiddrop}
        & 89.04 & 97.66 & 82.05 & 92.83 & 493.53 & 197.64
        & 61.60 & 101.23 & 67.94 & 58.11 & \underline{486.32} & 204.75 \\

        \textbf{Ours}
        & \textbf{90.61} & \textbf{99.37} & \textbf{85.82} & \textbf{93.73} & \textbf{396.12} & \textbf{134.49}
        & \textbf{62.31} & \textbf{102.40} & \textbf{68.59} & \textbf{59.10} & \textbf{439.52} & \textbf{139.44} \\

        \midrule

        \rowcolor{pruninggray}
        \multicolumn{13}{c}{\textit{Pruning rate: 70\%}} \\

        FastV~\cite{chen2024fastv}
        & 80.87 & 88.69 & 82.98 & 85.66 &859.47 & 392.52
        & 51.46 & 84.57 & 60.97 & 37.23 & 879.09 & 406.33 \\

        VisionZip~\cite{yang2025visionzip}
        & 86.09 & 94.41 & 76.66 & 91.06 & 359.04 & 119.71
        & 60.62 & 99.62 & 64.83 & 58.41 & 367.24 & 124.14 \\

        AnchorPrune~\cite{oh2026anchorprune}
        & 84.06 & 92.19 & 71.77 & 90.02 & 661.01 & 119.71
        & \underline{61.70} & \underline{101.40} & \underline{67.68} & \underline{58.55} & 688.15 & 124.14 \\

        SparseVLM~\cite{zhang2024sparsevlm}
        & 88.00 & 96.51 & 82.42 & 92.00 & \underline{343.66} & 120.57
        & 59.54 & 97.85 & 66.61 & 54.25 & 350.68 & 124.06 \\

        CLSE~\cite{chen2026spectral}
        & 73.33& 80.43 & 77.14& 79.01 & 375.36 & 109.61
        & 46.46 & 76.35 & 57.11 & 25.40 & 553.23 & 113.70 \\

        PriorTR~\cite{chen2026accelerating}
        & 84.17& 92.32 & \underline{85.51} & 88.39 & 350.26 & \underline{98.72}
        & 53.27 & 87.54 & 62.46 & 40.79 & 387.51 & \underline{102.43} \\

        PyramidDrop~\cite{xing2024pyramiddrop}
        & \underline{89.57} & \underline{98.23} & 84.09 & \underline{93.07} & 345.79 & 119.71
        & 59.49 & 97.76 & 67.01 & 53.30 & \underline{345.02} & 124.14 \\

        \textbf{Ours}
        & \textbf{91.01} & \textbf{99.82} & \textbf{87.24} & \textbf{93.94} & \textbf{294.69} & \textbf{75.81}
        & \textbf{62.02} & \textbf{101.92} & \textbf{68.38} & \textbf{58.60} & \textbf{341.39} & \textbf{78.73} \\

        \midrule

        \rowcolor{pruninggray}
        \multicolumn{13}{c}{\textit{Pruning rate: 90\%}} \\

        FastV~\cite{chen2024fastv}
        & 30.01& 32.91 & 51.19 & 9.73 & 849.29 & 392.52
        & 37.77 & 62.07 & 50.21 & 1.08 & 871.28 & 406.33 \\

        VisionZip~\cite{yang2025visionzip}
        & \underline{82.84} & \underline{90.85} & \underline{71.67} & \underline{89.09} & \textbf{203.20} & 41.77
        & 53.98 & 88.71 & 61.81 & 45.36 & \underline{251.40} & 43.53\\

        AnchorPrune~\cite{oh2026anchorprune}
        & 79.30 & 86.98 & 62.11 & 87.53 & 305.2 & 41.77
        & \underline{61.50} & \underline{101.07} & \underline{66.64} & \underline{59.97} & 314.80 & 43.53 \\

        SparseVLM~\cite{zhang2024sparsevlm}
        & 38.49 & 42.21 & 56.15 & 29.50 & 250.75 & 41.93
        & 38.45 & 63.19 & 50.71 & 3.46 & 256.41 & 43.89 \\

        CLSE~\cite{chen2026spectral}
        & 28.87& 31.66 & 51.23 & 4.81 & 225.26 & 28.77
        & 37.69 & 61.94 & 50.17 & 0.67 & 271.32 & 30.08 \\

        PriorTR ~\cite{chen2026accelerating}
        & 49.62 & 54.42 & 64.11 & 48.49 & 215.21 & \textbf{14.76}
        & 40.61 & 66.74 & 52.43 & 9.95 & 255.22 & \textbf{15.59} \\
        PyramidDrop~\cite{xing2024pyramiddrop}
        & -- & -- & -- & -- & -- & --
        & -- & -- & -- & -- & -- & -- \\

        \textbf{Ours}
        & \textbf{87.42} & \textbf{95.88} & \textbf{84.51} & \textbf{91.33} & \underline{210.35} & \underline{17.12}
        & \textbf{63.04} & \textbf{103.60} & \textbf{68.84} & \textbf{60.73} & \textbf{248.95} & \underline{18.03} \\

        \bottomrule
    \end{tabular*}
\end{table*}

\noindent\textbf{Baselines.}
We compare AnomalyPruning with the unpruned backbone and seven visual token pruning methods: FastV~\cite{chen2024fastv}, VisionZip~\cite{yang2025visionzip}, PyramidDrop~\cite{xing2024pyramiddrop}, AnchorPrune~\cite{oh2026anchorprune}, SparseVLM~\cite{zhang2024sparsevlm}, CLSE~\cite{chen2026spectral}, and PriorTR~\cite{chen2026accelerating}. These methods cover pre-LLM pruning, attention-based selection, and pruning based on contextual novelty or changes in token representations. We compare classification performance and inference cost at target reduction rates.

\begin{table*}[htbp]
    \centering
\vspace{-0.1cm}
    \caption{
        Ablation of the main components of AnomalyPruning.
        All variants use 70\% pruning ratio and stage allocation.
        ACC, BACC and F1 are reported in percentages.
    }
    \vspace{-0.2cm}
    \label{tab:main_ablation}
    \small
    \setlength{\tabcolsep}{5pt}
    \renewcommand{\arraystretch}{1.15}
    \begin{tabular*}{\textwidth}{@{\extracolsep{\fill}}lcccccccc@{}}
        \toprule
        \multirow{2}{*}{Variant}
        & \multirow{2}{*}{RABA}
        & \multirow{2}{*}{ADTP}
        & \multicolumn{3}{c}{MVTec AD~\cite{bergmann2019mvtec}}
        & \multicolumn{3}{c}{MMAD~\cite{jiang2025mmad}} \\
        \cmidrule(lr){4-6}
        \cmidrule(lr){7-9}
        & & &
        ACC $\uparrow$ & BACC $\uparrow$ & F1 $\uparrow$ &
        ACC $\uparrow$ & BACC $\uparrow$ & F1 $\uparrow$ \\
        \midrule
        Two-stage baseline
        & $\times$ & $\times$
        & 90.37 & 86.95 & 93.39 & 52.37 & 61.78 & 38.87 \\
        + RABA
        & $\checkmark$ & $\times$
        & 90.43 & 86.98 & 93.43 & 53.08 & 62.55 & 39.26 \\
        + ADTP
        & $\times$ & $\checkmark$
        & 90.84 & 86.99 & 93.82 & 61.87 & 68.31 & 58.29 \\
        RABA + ADTP
        & $\checkmark$ & $\checkmark$
        & \textbf{91.01} & \textbf{87.24} & \textbf{93.94} & \textbf{62.02} & \textbf{68.38} & \textbf{58.60} \\
        \bottomrule
    \end{tabular*}
\end{table*}

\begin{table*}[!t]
    \centering
    \begin{minipage}[t]{\columnwidth}
        \centering
        \vspace{-0.2cm}
        \caption{Ablation of branch depth \(J\) on MVTec AD.}
        \vspace{-0.2cm}
        \label{tab:ablation_branch_depth}
        \small
        \setlength{\tabcolsep}{3pt} 
        \renewcommand{\arraystretch}{1.10}
        \begin{tabular*}{\linewidth}{@{\extracolsep{\fill}}ccccc@{}}
            \toprule
            Dataset & \(J\) & ACC \(\uparrow\) & BACC \(\uparrow\) & F1 \(\uparrow\) \\
            \midrule
            \multirow{4}{*}{MVTec AD~\cite{bergmann2019mvtec}} 
            & 1 & 90.89 & 87.03 & 93.86 \\
            & 2 & 90.72 & 86.77 & 93.75 \\
            & \textbf{3} & \textbf{91.01} & \textbf{87.24} & \textbf{93.94} \\
            & 4 & 90.78 & 86.88 & 93.78 \\
            \bottomrule
        \end{tabular*}
    \end{minipage}\hfill
    \begin{minipage}[t]{\columnwidth}
        \centering
        \vspace{-0.2cm}
        \caption{Ablation of attachment layer \(s\) on MVTec AD.}
        \vspace{-0.2cm}
        \label{tab:ablation_attachment_layer}
        \small
        \setlength{\tabcolsep}{3pt} 
        \renewcommand{\arraystretch}{1.10}
        \begin{tabular*}{\linewidth}{@{\extracolsep{\fill}}ccccc@{}}
            \toprule
            Dataset & \(s\) & ACC \(\uparrow\) & BACC \(\uparrow\) & latency \(\downarrow\) \\
            \midrule
            \multirow{4}{*}{MVTec AD~\cite{bergmann2019mvtec}} 
            & 1 & 90.96 & 87.13 & 296 \\
            & \textbf{2} & \textbf{91.01} & 87.24 & \textbf{295} \\
            & 3 & 90.95 & \textbf{87.47} & 303 \\
            & 4 & 91.01 & 87.13 & 306 \\
            \bottomrule
        \end{tabular*}
    \end{minipage}
    \vspace{-0.3cm}
\end{table*}
\subsection{Quantitative Results}
\label{sec:Quantitative Results}
\begin{figure*}[!t]
    \centering
  \includegraphics[width=\linewidth]{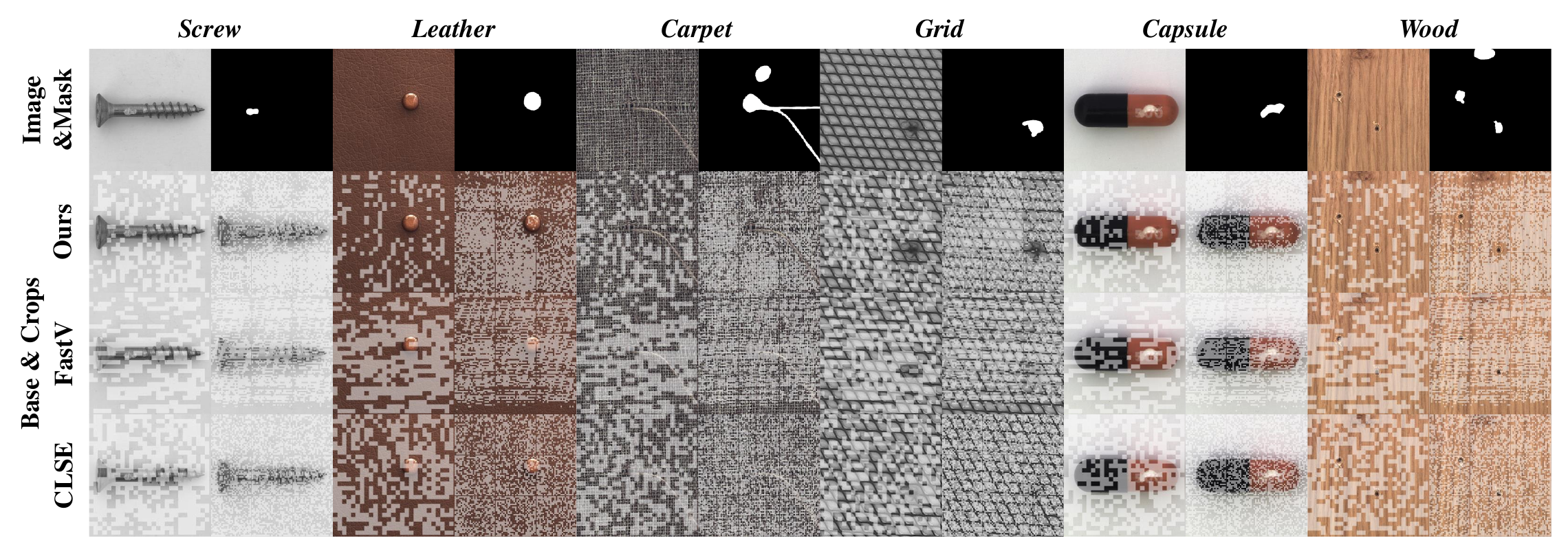} 
     \vspace{-0.9cm}
\caption{Visualization of token pruning on MVTec AD with AnomalyPruning, FastV, and CLSE. The top row shows input images and ground-truth anomaly masks. In the remaining rows, each pair shows retained tokens in the base image (left) and local crops (right). Gray regions indicate tokens removed at a pruning ratio of 50\%.}

    \label{Figure7}
       \vspace{-0.6cm}
\end{figure*}
Table~\ref{tab:main_results} compares AnomalyPruning with seven visual token pruning methods on MVTec AD~\cite{bergmann2019mvtec} and MMAD~\cite{jiang2025mmad} using LLaVA-OneVision-7B. At pruning ratios of 50\%, 70\%, and 90\%, AnomalyPruning achieves the highest ACC and BACC among the compared pruning methods on both datasets.
On MVTec AD, AnomalyPruning achieves 91.01\% ACC at 70\% pruning, only 0.17 percentage points below the unpruned model. At 90\% pruning, its ACC and BACC exceed VisionZip by 4.58 and 12.84 percentage points, respectively. On MMAD, our method exceeds the unpruned model’s ACC at all three pruning ratios, reaching 63.04\% at 90\% pruning, 2.19 and 1.54 percentage points above the unpruned model and AnchorPrune, respectively. AnomalyPruning achieves $3.09\times$ and $2.79\times$ speedups in terms of latency on MVTec AD and MMAD, respectively, at 70\% pruning. Although some baselines achieve lower latency or post-prefill KV cache, AnomalyPruning provides higher classification accuracy.

\subsection{Qualitative Results}
\label{sec:Qualitative Results}
As shown in Fig.~\ref{Figure7}, Redundancy-Aware Budget Allocation assigns larger retention budgets to crops containing anomalous details. This preserves more tokens around small anomalies in Screw, Leather, and Capsule, as well as anomalous patterns on the textured surfaces of Carpet, Grid, and Wood. Attention-Distilled Token Pruning ranks the remaining tokens using predicted deep-layer text-to-vision attention. This ranking helps preserve anomaly-related evidence while removing tokens that are less relevant to the inspection question. Compared with other methods, AnomalyPruning aggressively prunes local crops while retaining visual evidence of their anomalies. For the global base image, anomaly-related tokens are also preferentially retained. These visualizations show that AnomalyPruning preserves critical anomaly evidence even at high token pruning ratios.

\subsection{Ablation Study}
\label{sec:Ablation Study}
\noindent\textbf{Effectiveness of RABA and ADTP.}
Table~\ref{tab:main_ablation} evaluates the individual and combined contributions of RABA and ADTP at a 70\% pruning ratio. The two-stage baseline uses uniform crop budgets and native shallow-layer attention. Adding RABA alone improves ACC by 0.06\% and 0.71\% on MVTec AD and MMAD, respectively, indicating modest benefits from adapting retention budgets to crop content. ADTP yields larger ACC gains of 0.47\% and 9.50\%. Its improvement is particularly pronounced on MMAD, where BACC and F1 increase by 6.53\% and 19.42\%, respectively, suggesting that the predicted deep-layer attention provides more effective guidance for token selection.
Combining both modules achieves the highest ACC, BACC, and F1 on both datasets, reaching 91.01\% and 62.02\% ACC on MVTec AD and MMAD, respectively. Compared with ADTP alone, adding RABA further improves ACC by 0.17\% and 0.15\%, with consistent improvements in BACC and F1. These results show that ADTP yields larger accuracy gains, while adaptive crop budgets remain beneficial when token selection is guided by distilled attention.

\noindent\textbf{Effect of Branch Depth.}
Table~\ref{tab:ablation_branch_depth} shows that performance remains relatively stable across branch depths, with ACC varying by only 0.29 percentage points. Setting $J=3$ achieves the highest ACC, BACC, and F1 of 91.01\%, 87.24\%, and 93.93\%, respectively. Increasing the depth to $J=4$ provides no further improvement. We therefore adopt $J=3$ as the default.

\noindent\textbf{Effect of Attachment Layer.}
As shown in Table~\ref{tab:ablation_attachment_layer}, $s=2$ and $s=4$ achieve the highest ACC of 91.01\%, while $s=2$ yields the lowest reported first-token latency of 295 ms. Although $s=3$ achieves the highest BACC of 87.47\%, its latency increases to 303 ms. We therefore choose $s=2$ to balance classification accuracy and inference efficiency.


%% file: sec/5_conclusion.tex
\section{Conclusion}
\label{sec:Conclusion}
We presented AnomalyPruning, a two-stage visual token pruning framework for efficient industrial anomaly detection with large multimodal models. Before the LLM, redundancy-aware budget allocation adapts crop retention budgets to visual content, followed by token selection and feature merging. Within the LLM, attention self-distillation provides a shallow branch with task-relevance estimates for token pruning across the base image and local crops. Experiments on MVTec AD and MMAD show that AnomalyPruning achieves the highest ACC and BACC among the reported pruning methods across the evaluated pruning ratios. At 70\% pruning, it reduces latency by 67.63\% and 64.21\% relative to the unpruned backbone while achieving 91.01\% and 62.02\% accuracy, respectively, demonstrating an effective balance between classification performance and latency while preserving anomaly-related visual evidence.

%% file: sec/6_LLM_Usage_Statement.tex
\section*{LLM Usage Statement}
We used DeepSeek to polish text originally written by the authors, improving grammar, clarity and readability.

%% file: sec/7_suppl.tex
\clearpage
\setcounter{page}{1}
\maketitlesupplementary
\begin{strip}
\begin{minipage}{\textwidth}
\centering
\setlength{\tabcolsep}{3.2pt}
\renewcommand{\arraystretch}{1.08}
\scriptsize
\captionsetup{type=table}
\captionof{table}{Comparison of token pruning methods on LLaVA-NeXT.
ACC, Ratio, BACC, and F1 are reported in percent.
Ratio is the displayed ACC divided by the corresponding unpruned ACC,
multiplied by 100. Latency is measured in ms per image and KV cache
in MiB per sample. Within each dataset and pruning rate, the best result
is shown in bold and the second-best is underlined.
A dash indicates an unavailable result.}
\label{tab:llava_next_pruning}
\resizebox{1\linewidth}{!}{
\begin{tabular*}{\textwidth}{@{\extracolsep{\fill}}l*{12}{c}@{}}
\toprule
 & \multicolumn{6}{c}{\textbf{MVTec AD}}
 & \multicolumn{6}{c}{\textbf{MMAD}} \\
\cmidrule(lr){2-7}\cmidrule(lr){8-13}
\textbf{Method}
 & ACC$\uparrow$ & Ratio$\uparrow$ & BACC$\uparrow$
 & F1$\uparrow$ & Lat.$\downarrow$ & KV Cache$\downarrow$
 & ACC$\uparrow$ & Ratio$\uparrow$ & BACC$\uparrow$
 & F1$\uparrow$ & Lat.$\downarrow$ & KV Cache$\downarrow$ \\
\midrule
\rowcolor{pruninggray}
\multicolumn{13}{c}{\textit{Unpruned baseline}} \\
LLaVA-NeXT
 & 80.00 & 100.00 & 70.20 & 86.98 & 510.87 & 1875.19
 & 52.53 & 100.00 & 61.47 & 40.46 & 496.47 & 1879.00 \\
\midrule
\rowcolor{pruninggray}
\multicolumn{13}{c}{\textit{Pruning rate: 50\%}} \\
FastV
 & 78.20 & 97.75 & 69.12 & 85.28 & 506.41 & 1875.19
 & 47.40 & 90.23 & 57.42 & 29.27 & 500.63 & 1879.00 \\
VisionZip
 & 79.71 & 99.64 & 68.32 & 87.01 & 260.54 & 950.19
 & 52.37 & 99.70 & 61.35 & 40.11 & 258.80 & 954.00 \\
AnchorPrune
 & \underline{80.99} & \underline{101.24} & 67.78 & \underline{88.11} & 474.22 & 950.19
 & 52.68 & 100.29 & 61.46 & \textbf{43.41} & 475.60 & 954.00 \\
SparseVLM
 & 80.75 & 100.94 & 68.90 & 87.78 & 262.49 & 948.57
 & 53.59 & 102.02 & 62.14 & 43.01 & 265.72 & 953.35 \\
CLSE
 & 78.72 & 98.40 & 64.68 & 86.73 & 287.30 & 920.19
 & 49.50 & 94.23 & 58.73 & 35.13 & 286.17 & 924.00 \\
PriorTR
 & 79.25 & 99.06 & 69.08 & 86.51 & 265.69 & \underline{888.69}
 & 48.91 & 93.11 & 58.58 & 32.84 & 268.60 & \underline{892.50} \\
PyramidDrop
 & 80.64 & 100.80 & \underline{69.42} & 87.61 & \underline{256.42} & 950.32
 & \underline{53.74} & \underline{102.30} & \underline{62.19} & 43.27 & \underline{258.61} & 954.13 \\
\textbf{Ours}
 & \textbf{81.13} & \textbf{101.41} & \textbf{70.32} & \textbf{88.53} & \textbf{234.18} & \textbf{686.82}
 & \textbf{53.97} & \textbf{102.74} & \textbf{62.91} & \underline{43.31} & \textbf{246.47} & \textbf{690.63} \\
\midrule
\rowcolor{pruninggray}
\multicolumn{13}{c}{\textit{Pruning rate: 70\%}} \\
FastV
 & 66.55 & 83.19 & 65.49 & 74.73 & 443.80 & 1875.19
 & 40.38 & 76.87 & 52.11 & 10.00 & 432.53 & 1879.00 \\
VisionZip
 & 79.71 & 99.64 & 67.78 & 87.08 & \underline{188.90} & 580.19
 & 53.27 & 101.40 & 61.80 & 43.52 & 190.31 & 584.00 \\
AnchorPrune
 & 78.72 & 98.40 & 62.26 & 87.06 & 317.99 & 580.19
 & \underline{53.58} & \underline{102.00} & 61.82 & 42.19 & 317.94 & 584.00 \\
SparseVLM
 & \underline{80.70} & \underline{100.88} & \underline{68.12} & \textbf{87.83} & 191.44 & 578.30
 & 53.41 & 101.68 &  \underline{62.07} & 43.66 & 191.64 & 583.59 \\
CLSE
 & 77.04 & 96.30 & 61.17 & 85.89 & 214.25 & 538.69
 & 47.24 & 89.93 & 56.78 & 30.69 & 216.24 & 542.50 \\
PriorTR
 & 77.28 & 96.60 & 67.93 & 85.00 & 194.87 & \underline{494.19}
 & 45.03 & 85.72 & 55.56 & 23.51 & 194.20 & \underline{498.00} \\
PyramidDrop
 & 79.48 & 99.35 & 65.80 & 87.17 & 189.16 & 580.32
 & 53.48 & 101.81 & 61.90 & \underline{43.69} & \textbf{187.97} & 584.13 \\
\textbf{Ours}
 & \textbf{80.75} & \textbf{100.94} & \textbf{70.11} & \underline{87.61} & \textbf{187.31} & \textbf{396.19}
 & \textbf{53.85} & \textbf{102.51} & \textbf{62.17} & \textbf{43.95} & \underline{189.99} & \textbf{400.00} \\
\midrule
\rowcolor{pruninggray}
\multicolumn{13}{c}{\textit{Pruning rate: 90\%}} \\
FastV
 & 40.23 & 50.29 & 50.14 & 41.05 & 426.43 & 1875.19
 & 37.52 & 71.43 & 50.04 & 0.16 & 430.87 & 1879.00 \\
VisionZip
 & \underline{78.09} & \underline{97.61} & \underline{67.81} & \underline{85.73} & \textbf{123.94} & 210.19
 & 50.31 & 95.77 & 59.18 & 37.43 & \textbf{123.03} & 214.00 \\
AnchorPrune
 & 74.38 & 92.98 & 53.01 & 85.01 & 165.38 & 210.19
 & \underline{51.82} & \underline{98.65} & \underline{60.19} & \underline{40.76} & 165.52 & 214.00 \\
SparseVLM
 & 56.81 & 71.01 & 63.46 & 62.32 & 128.55 & 208.73
 & 39.77 & 75.71 & 51.74 & 7.58 & 129.51 & 214.51 \\
CLSE
 & 72.41 & 90.51 & 53.95 & 83.27 & 148.85 & 156.69
 & 43.63 & 83.06 & 53.63 & 23.33 & 146.21 & 160.50 \\
PriorTR
 & 52.23 & 65.29 & 52.91 & 61.10 & \underline{125.23} & \textbf{99.19}
 & 37.85 & 72.05 & 50.26 & 1.44 & \underline{125.78} & \textbf{103.00} \\
PyramidDrop
 & -- & -- & -- & -- & -- & --
 & -- & -- & -- & -- & -- & -- \\
\textbf{Ours}
 & \textbf{80.41} & \textbf{100.51} & \textbf{70.34} & \textbf{87.29} & 144.52 & \underline{105.94}
 & \textbf{52.45} & \textbf{99.85} & \textbf{60.83} & \textbf{41.87} & 153.67 & \underline{109.75} \\
\bottomrule
\end{tabular*}}
  \vspace{-1.5\baselineskip}
   \label{abl:low_sup}
\end{minipage}
\end{strip}

\section{Additional Experiments}
\label{sec:supp_additional_experiments}


\noindent\textbf{Generalization across Backbones.}
We further evaluate AnomalyPruning on LLaVA-NeXT to examine whether the improvements observed on LLaVA-OV extend to another multimodal backbone.
Table~\ref{tab:llava_next_pruning} shows that our method achieves the highest ACC and BACC among the compared pruning methods on both datasets at all three pruning rates.
At 90\% pruning, it retains 100.51\% and 99.85\% of the unpruned ACC on MVTec AD and MMAD, respectively, indicating that substantial compression remains possible without a marked loss of classification accuracy.
The improvement also extends to computational efficiency: at 70\% pruning, latency decreases from 510.87 to 187.31~ms on MVTec AD and from 496.47 to 189.99~ms on MMAD, while the corresponding KV cache decreases from 1875.19 to 396.19~MiB and from 1879.00 to 400.00~MiB.
These results are consistent with the complementary roles of the two stages: pre-LLM compression reduces redundant visual representations, and attention-based pruning subsequently retains information relevant to the question.
Although individual baselines achieve lower latency or smaller KV caches at aggressive pruning rates, AnomalyPruning maintains stronger ACC and BACC.
The comparison therefore supports the generalization of the proposed framework across the two evaluated backbones and demonstrates a favorable balance between classification performance and inference cost.

\begin{table*}[!tb]
    \centering
    \setlength{\tabcolsep}{3.2pt}
    \renewcommand{\arraystretch}{1.08}
    \scriptsize
    \caption{Effect of RABA allocation strategies on LLaVA-OV.
    ACC, BACC, and F1 are reported in percentages. Lat.\ is reported in milliseconds and post-prefill KV cache in MiB per sample.
    Within each pruning rate, bold and underlined values indicate the best and second-best distinct results, respectively.
    Metrics with identical values across all settings in a group are unmarked.}
    \label{tab:supp_raba_allocation}

    \begin{tabular*}{\textwidth}{@{\extracolsep{\fill}}l*{10}{c}@{}}
        \toprule
        \multirow{2}{*}{\textbf{Allocation}}
        & \multicolumn{5}{c}{\textbf{MVTec AD}}
        & \multicolumn{5}{c}{\textbf{MMAD}} \\
        \cmidrule(lr){2-6}\cmidrule(lr){7-11}
        & ACC $\uparrow$ & BACC $\uparrow$ & F1 $\uparrow$ & Lat.\ $\downarrow$ & KV Cache $\downarrow$
        & ACC $\uparrow$ & BACC $\uparrow$ & F1 $\uparrow$ & Lat.\ $\downarrow$ & KV Cache $\downarrow$ \\
        \midrule
        \rowcolor{pruninggray}
        \multicolumn{11}{c}{\textit{Pruning rate: 50\%}} \\
        Uniform
        & 90.58 & 85.78 & 93.68 & 400.82 & 134.49
        & \underline{62.10} & \underline{68.48} & 58.67 & 446.02 & 139.44 \\
        Global only
        & \underline{90.60} & \underline{85.80} & 93.70 & 396.58 & 134.49
        & 61.97 & 68.28 & 58.63 & 441.14 & 139.44 \\
        Local only
        & 90.49 & 85.72 & 93.64 & 396.62 & 134.49
        & 61.89 & 68.25 & 58.45 & 440.65 & 139.44 \\
       
        Shuffled (seed 0)
        & 90.55 & 85.77 & 93.70 & 396.73 & 134.49
        & 62.09 & 68.40 & 58.75 & 441.17 & 139.44 \\
        Shuffled (seed 1)
        & 90.49 & 85.61 & 93.66 & 403.88 & 134.49
        & 62.00 & 68.31 & 58.67 & 440.95 & 139.44 \\
        Shuffled (seed 2)
        & \underline{90.60} & 85.79 & \underline{93.71} & \textbf{395.20} & 134.49
        & \underline{62.10} & 68.37 & \underline{58.85} & \underline{440.53} & 139.44 \\
         \textbf{Global + Local}
        & \textbf{90.61} & \textbf{85.82} & \textbf{93.73} & \underline{395.44} & 134.49
        & \textbf{62.31} & \textbf{68.59} & \textbf{59.10} & \textbf{439.52} & 139.44 \\
        \midrule
        \rowcolor{pruninggray}
        \multicolumn{11}{c}{\textit{Pruning rate: 70\%}} \\
        Uniform
        & 90.84 & 86.99 & 93.82 & 300.71 & 75.81
        & 61.87 & 68.31 & 58.29 & 339.23 & 78.73 \\
        Global only
        & \underline{90.90} & \underline{87.16} & \underline{93.86} & 296.73 & 75.81
        & \underline{62.00} & \underline{68.36} & 58.42 & 336.38 & 78.73 \\
        Local only
        & 90.72 & 86.91 & 93.74 & 297.86 & 75.81
        & 61.96 & 68.33 & \underline{58.45} & 335.17 & 78.73 \\
       
        Shuffled (seed 0)
        & 90.72 & 86.84 & 93.75 & 296.86 & 75.81
        & 61.58 & 68.08 & 57.84 & 335.46 & 78.73 \\
        Shuffled (seed 1)
        & 90.61 & 86.56 & 93.68 & \textbf{295.60} & 75.81
        & 61.50 & 67.98 & 57.77 & 335.31 & 78.73 \\
        Shuffled (seed 2)
        & 90.67 & 86.87 & 93.70 & 310.21 & 75.81
        & 61.60 & 68.08 & 57.88 & \underline{334.67} & 78.73 \\
         \textbf{Global + Local}
        & \textbf{91.01} & \textbf{87.24} & \textbf{93.94} & \underline{296.05} & 75.81
        & \textbf{62.02} & \textbf{68.38} & \textbf{58.60} & \textbf{334.54} & 78.73 \\
        \midrule
        \rowcolor{pruninggray}
        \multicolumn{11}{c}{\textit{Pruning rate: 90\%}} \\
        Uniform
        & 87.36 & 84.33 & 91.30 & 219.28 & 17.12
        & 62.83 & 68.68 & 60.40 & 255.80 & 18.03 \\
        Global only
        & 87.36 & 84.40 & 91.29 & 216.71 & 17.12
        & 62.91 & 68.72 & 60.56 & 253.79 & 18.03 \\
        Local only
        & \underline{87.40} & 84.48 & 91.25 & 216.87 & 17.12
        & \underline{63.01} & \underline{68.75} & \underline{60.69} & 253.89 & 18.03 \\
        
        Shuffled (seed 0)
        & 87.38 & 84.48 & 91.30 & 216.88 & 17.12
        & 62.61 & 68.59 & 59.91 & 252.98 & 18.03 \\
        Shuffled (seed 1)
        & 87.38 & \underline{84.50} & \underline{91.31} & 216.86 & 17.12
        & 62.51 & 68.56 & 59.69 & 252.74 & 18.03 \\
        Shuffled (seed 2)
        & 87.35 & 84.33 & 91.28 & \textbf{215.83} & 17.12
        & 62.28 & 68.36 & 59.38 & \underline{252.46} & 18.03 \\
        \textbf{Global + Local}
        & \textbf{87.42} & \textbf{84.51} & \textbf{91.33} & \underline{216.41} & 17.12
        & \textbf{63.04} & \textbf{68.84} & \textbf{60.73} & \textbf{252.41} & 18.03 \\
        \bottomrule
    \end{tabular*}
\end{table*}

\noindent\textbf{Effect of Crop Budget Allocation.}
Table~\ref{tab:supp_raba_allocation} compares crop budget allocation strategies under the same total retention budget.
Combining global and local feature consistency achieves the highest ACC, BACC, and F1 on both datasets at all three pruning rates.
At 70\% pruning, ACC improves over uniform allocation by 0.17 and 0.15 percentage points on MVTec AD and MMAD, respectively.
The improvements are modest but consistent with the motivation for allocating tokens according to crop content.
The global estimate characterizes the corresponding region in the thumbnail, while the local estimate captures variation at higher spatial resolution; combining them avoids relying on either resolution alone.
The shuffled variants permute the allocated budgets across crops within each image, preserving the budget values and their total while removing their correspondence to crop content.
Their lower performance across the three random seeds, particularly on MMAD, supports the importance of this correspondence rather than unequal allocation alone.
KV cache usage remains identical within each pruning rate, confirming that these gains are obtained by redistributing the available budget rather than retaining more tokens.

\begin{table*}[!tb]
    \centering
    \setlength{\tabcolsep}{3.2pt}
    \renewcommand{\arraystretch}{1.08}
    \scriptsize
    \caption{Effect of attention distillation on LLaVA-OV.
    ACC, BACC, and F1 are reported in percentages. Lat.\ is reported in milliseconds and post-prefill KV cache in MiB per sample.
    Within each pruning rate, bold and underlined values indicate the best and second-best distinct results, respectively.
    Metrics with identical values across all settings in a group are unmarked.}
    \label{tab:supp_adtp_distillation}

    \begin{tabular*}{\textwidth}{@{\extracolsep{\fill}}l*{10}{c}@{}}
        \toprule
        \multirow{2}{*}{\textbf{Attention source}}
        & \multicolumn{5}{c}{\textbf{MVTec AD}}
        & \multicolumn{5}{c}{\textbf{MMAD}} \\
        \cmidrule(lr){2-6}\cmidrule(lr){7-11}
        & ACC $\uparrow$ & BACC $\uparrow$ & F1 $\uparrow$ & Lat.\ $\downarrow$ & KV Cache $\downarrow$
        & ACC $\uparrow$ & BACC $\uparrow$ & F1 $\uparrow$ & Lat.\ $\downarrow$ & KV Cache $\downarrow$ \\
        \midrule
        \rowcolor{pruninggray}
        \multicolumn{11}{c}{\textit{Pruning rate: 50\%}} \\
        Native shallow attention
        & \underline{90.32} & \underline{84.56} & \underline{93.45} & \textbf{387.45} & 134.49
        & 58.28 & 66.27 & 50.77 & \textbf{438.75} & 139.44 \\
        Copied branch (no distillation)
        & 90.26 & 84.46 & 93.42 & \underline{394.54} & 134.49
        & \underline{60.79} & \underline{68.10} & \underline{55.36} & 443.24 & 139.44 \\
        \textbf{Distilled branch}
        & \textbf{90.61} &\textbf{85.82} & \textbf{93.73} & 394.65 & 134.49
        & \textbf{62.31} & \textbf{68.59} & \textbf{59.10} & \underline{443.23} & 139.44 \\
        \midrule
        \rowcolor{pruninggray}
        \multicolumn{11}{c}{\textit{Pruning rate: 70\%}} \\
        Native shallow attention
        & 89.97 & \underline{87.14} & 93.05 & \textbf{290.09} & 75.81
        & 52.08 & 61.55 & 38.26 & \textbf{296.10} & 78.73 \\
        Copied branch (no distillation)
        & \underline{90.03} & 87.11 & \underline{93.10} & \underline{297.15} & 75.81
        & \underline{58.01} & \underline{66.19} & \underline{49.97} & \underline{335.12} & 78.73 \\
        \textbf{Distilled branch}
        & \textbf{91.01} & \textbf{87.24} & \textbf{93.94} & 297.16 & 75.81
        & \textbf{62.02} & \textbf{68.38} & \textbf{58.60} & 335.84 & 78.73 \\
        \midrule
        \rowcolor{pruninggray}
        \multicolumn{11}{c}{\textit{Pruning rate: 90\%}} \\
        Native shallow attention
        & 81.10 & 82.02 & 85.51 & \textbf{213.29} & 17.12
        & 40.84 & 52.65 & 10.43 & \textbf{212.28} & 18.03 \\
        Copied branch (no distillation)
        & \underline{84.81} & \underline{83.56} & \underline{88.82} & 218.73 & 17.12
        & \underline{42.71} & \underline{54.13} & \underline{15.68} & \underline{249.43} & 18.03 \\
        \textbf{Distilled branch}
        & \textbf{87.42} & \textbf{84.51} & \textbf{91.33} & \underline{218.03} & 17.12
        & \textbf{63.04} & \textbf{68.84} & \textbf{60.73} & 249.59 & 18.03 \\
        \bottomrule
    \end{tabular*}
\end{table*}

\noindent\textbf{Effect of Attention Distillation.}
Table~\ref{tab:supp_adtp_distillation} compares native shallow attention, a copied Transformer branch without distillation, and the distilled branch.
Distillation achieves the highest ACC, BACC, and F1 on both datasets across all pruning rates.
Compared with the copied branch, the ACC gains on MMAD increase from 1.52 percentage points at 50\% pruning to 4.01 at 70\% and 20.33 at 90\%; the corresponding gain on MVTec AD at 90\% pruning is 2.61 points.
Thus, the benefit becomes more pronounced when fewer visual tokens can be retained and ranking errors are more consequential.
The copied branch also outperforms native shallow attention in most settings, but the additional improvement after distillation shows that branch capacity alone does not explain the results.
Deep-layer supervision provides more effective guidance for predicting task-relevant attention from shallow representations.
The copied and distilled branches have comparable inference latency and identical KV cache usage within each pruning rate.
The accuracy improvement therefore comes primarily from the learned attention prediction rather than a larger inference budget, supporting the use of attention distillation for early token pruning.

\begin{table*}[!tb]
    \centering
    \setlength{\tabcolsep}{3.2pt}
    \renewcommand{\arraystretch}{1.08}
    \scriptsize
    \caption{Effect of the stage allocation parameter $\lambda$ on LLaVA-OV.
    ACC, BACC, and F1 are reported in percentages, and post-prefill KV cache in MiB per sample.
    Within each pruning rate, bold and underlined values indicate the best and second-best distinct results, respectively.}
    \label{tab:supp_stage_allocation}

    \begin{tabular*}{\textwidth}{@{\extracolsep{\fill}}l*{8}{c}@{}}
        \toprule
        \multirow{2}{*}{$\lambda$}
        & \multicolumn{4}{c}{\textbf{MVTec AD}}
        & \multicolumn{4}{c}{\textbf{MMAD}} \\
        \cmidrule(lr){2-5}\cmidrule(lr){6-9}
        & ACC $\uparrow$ & BACC $\uparrow$ & F1 $\uparrow$ & KV Cache $\downarrow$
        & ACC $\uparrow$ & BACC $\uparrow$ & F1 $\uparrow$ & KV Cache $\downarrow$ \\
        \midrule
        \rowcolor{pruninggray}
        \multicolumn{9}{c}{\textit{Pruning rate: 50\%}} \\
        0 & 88.46 & 81.66 & 92.42 & 141.97 & 62.09 & 67.89 & 57.95 & 147.17 \\
        0.1 & 89.22 & 82.78 & 92.91 & 140.92 & 62.17 & 68.02 & 58.60 & 146.08 \\
        0.3 & 90.38 & 84.92 & 93.62 & 138.76 & 62.18 & 68.13 & 58.74 & 143.85 \\
        0.5 & 90.55 & 85.64 & 93.70 & 136.61 & 62.26 & 68.21 & 58.91 & 141.63 \\
        \textbf{0.7} & \textbf{90.61} & \textbf{85.82} & \textbf{93.73} & 134.49 & \textbf{62.31} & \textbf{68.59} & \textbf{59.10} & 139.44 \\
        0.9 & \underline{90.58} & \underline{85.78} & \underline{93.72} & \underline{132.34} & \underline{62.28} & \underline{68.56} & \underline{59.06} & \underline{137.21} \\
        1 & 90.56 & 85.75 & 93.70 & \textbf{131.29} & 62.25 & 68.54 & 59.03 & \textbf{136.12} \\
        \midrule
        \rowcolor{pruninggray}
        \multicolumn{9}{c}{\textit{Pruning rate: 70\%}} \\
        0 & 85.91 & 77.01 & 90.90 & 86.31 & 61.65 & 67.97 & 57.84 & 89.59 \\
        0.1 & 87.65 & 80.09 & 91.94 & 84.80 & 61.76 & 68.08 & 58.08 & 88.03 \\
        0.3 & 88.99 & 82.82 & 92.73 & 81.81 & 61.88 & 68.21 & 58.31 & 84.95 \\
        0.5 & 89.97 & 84.98 & 93.31 & 78.79 & 61.98 & 68.31 & 58.51 & 81.82 \\
        \textbf{0.7} & \textbf{91.01} & \textbf{87.24} & \textbf{93.94} & 75.81 & \textbf{62.02} & \textbf{68.38} & \textbf{58.60} & 78.73 \\
        0.9 & \underline{90.96} & \underline{87.18} & \underline{93.91} & \underline{72.83} & \underline{61.99} & \underline{68.35} & \underline{58.56} & \underline{75.65} \\
        1 & 90.93 & 87.15 & 93.88 & \textbf{71.32} & 61.97 & 68.32 & 58.53 & \textbf{74.09} \\
        \midrule
        \rowcolor{pruninggray}
        \multicolumn{9}{c}{\textit{Pruning rate: 90\%}} \\
        0 & 81.51 & 69.48 & 88.30 & 30.64 & 61.58 & 67.07 & 59.51 & 32.02 \\
        0.1 & 86.67 & 79.68 & 91.21 & 28.72 & 62.17 & 67.78 & 59.83 & 30.02 \\
        0.3 & 86.98 & 84.08 & 91.25 & 24.86 & 62.55 & 68.25 & 60.17 & 26.04 \\
        0.5 & \underline{87.25} & \underline{84.36} & \underline{91.30} & 20.97 & 62.87 & 68.61 & 60.51 & 22.02 \\
        \textbf{0.7} & \textbf{87.42} & \textbf{84.51} & \textbf{91.33} & 17.12 & \textbf{63.04} & \textbf{68.84} & \textbf{60.73} &  18.03 \\
        0.9 & 86.55 & 81.02 & 90.99 & \underline{13.27} & \underline{63.00} & \underline{68.79} & \underline{60.69} & \underline{14.05} \\
        1 & 85.97& 82.10 & 90.40 & \textbf{11.34} & 62.48 & 68.59 & 59.56 & \textbf{12.05} \\
        \bottomrule
    \end{tabular*}
\end{table*}

\noindent\textbf{Effect of Stage Allocation.}
Table~\ref{tab:supp_stage_allocation} evaluates the stage allocation parameter $\lambda$, which determines how much of the overall pruning budget is assigned to pre-LLM compression.
Setting $\lambda=0.7$ achieves the highest ACC, BACC, and F1 on both datasets across all three pruning rates.
At 90\% pruning, its ACC on MVTec AD exceeds those of $\lambda=0$ and $\lambda=1$ by 5.91 and 1.45 percentage points, respectively.
The two extremes highlight the complementary roles of the stages.
Without pre-LLM compression, the framework cannot exploit feature aggregation to consolidate redundant information before task-relevant selection.
Conversely, assigning the full target reduction to pre-LLM compression limits the opportunity to select tokens using their relevance to the input question.
Increasing $\lambda$ consistently reduces KV cache usage because fewer visual tokens enter the LLM, but the smallest cache does not coincide with the highest classification accuracy.
The selected value therefore balances redundancy reduction with task-relevant information preservation: it compresses a substantial proportion of visual tokens before they enter the LLM while retaining sufficient candidates for the second stage.

\begin{table*}[!tb]
    \centering
    \setlength{\tabcolsep}{3.2pt}
    \renewcommand{\arraystretch}{1.08}
    \scriptsize
    \caption{Sensitivity to the minimum retention budget $k_{\min}$ per local crop on LLaVA-OV.
    ACC, BACC, and F1 are reported in percentages, and post-prefill KV cache in MiB per sample.
    Within each pruning rate, bold and underlined values indicate the best and second-best distinct results, respectively.
    Metrics with identical values across all settings in a group are unmarked.}
    \label{tab:supp_min_crop_budget}

    \begin{tabular*}{\textwidth}{@{\extracolsep{\fill}}l*{8}{c}@{}}
        \toprule
        \multirow{2}{*}{$k_{\min}$}
        & \multicolumn{4}{c}{\textbf{MVTec AD}}
        & \multicolumn{4}{c}{\textbf{MMAD}} \\
        \cmidrule(lr){2-5}\cmidrule(lr){6-9}
        & ACC $\uparrow$ & BACC $\uparrow$ & F1 $\uparrow$ & KV Cache $\downarrow$
        & ACC $\uparrow$ & BACC $\uparrow$ & F1 $\uparrow$ & KV Cache $\downarrow$ \\
        \midrule
        \rowcolor{pruninggray}
        \multicolumn{9}{c}{\textit{Pruning rate: 50\%}} \\
        0
        & \underline{90.55} & \textbf{85.85} & \underline{93.68} & 134.49
        & 62.25 & 68.52 & 59.03 & 139.44 \\
        2
        & \underline{90.55} & \textbf{85.85} & \underline{93.68} & 134.49
        & \underline{62.30} & \underline{68.58} & \underline{59.06} & 139.44 \\
        4
        & \textbf{90.61} & \underline{85.82} & \textbf{93.73} & 134.49
        & \textbf{62.31} & \textbf{68.59} & \textbf{59.10} & 139.44 \\
        8
        & 90.49 & 85.81 & 93.64 & 134.49
        & 62.09 & 68.40 & 58.76 & 139.44 \\
        16
        & 90.49 & 85.81 & 93.64 & 134.49
        & 62.07 & 68.37 & 58.75 & 139.44 \\
        \midrule
        \rowcolor{pruninggray}
        \multicolumn{9}{c}{\textit{Pruning rate: 70\%}} \\
        0
        & \textbf{91.07} & \underline{87.35} & \textbf{93.97} & 75.81
        & 61.94 & 68.28 & 58.54 & 78.73 \\
        2
        & \underline{91.01} & 87.31 & 93.93 & 75.81
        & \textbf{62.04} & \textbf{68.40} & \textbf{58.62} & 78.73 \\
        4
        & \underline{91.01} & 87.24 & \underline{93.94} & 75.81
        & \underline{62.02} & \underline{68.38} & \underline{58.60} & 78.73 \\
        8
        & \underline{91.01} & 87.24 & \underline{93.94} & 75.81
        & 61.99 & 68.33 & \underline{58.60} & 78.73 \\
        16
        & \underline{91.01} & \textbf{87.38} & 93.93 & 75.81
        & 61.84 & 68.18 & 58.42 & 78.73 \\
        \midrule
        \rowcolor{pruninggray}
        \multicolumn{9}{c}{\textit{Pruning rate: 90\%}} \\
        0
        & \underline{87.42} & 84.44 & \underline{91.34} & 17.12
        & \textbf{63.27} & \textbf{69.00} & \textbf{61.10} & 18.03 \\
        2
        & \textbf{87.54} & \textbf{84.66} & \textbf{91.41} & 17.12
        & \underline{63.22} & \underline{68.99} & \underline{60.98} & 18.03 \\
        4
        & \underline{87.42} & \underline{84.51} & 91.33 & 17.12
        & 63.04 & 68.84 & 60.73 & 18.03 \\
        8
        & \underline{87.42} & 84.44 & \underline{91.34} & 17.12
        & 63.14 & 68.90 & 60.90 & 18.03 \\
        16
        & \underline{87.42} & 84.44 & \underline{91.34} & 17.12
        & 63.19 & 68.98 & 60.90 & 18.03 \\
        \bottomrule
    \end{tabular*}
\end{table*}

\begin{table*}[!tb]
    \centering
    \setlength{\tabcolsep}{3.2pt}
    \renewcommand{\arraystretch}{1.08}
    \scriptsize
    \caption{Sensitivity to the RABA allocation temperature $\tau$ on LLaVA-OV.
    ACC, BACC, and F1 are reported in percentages, and post-prefill KV cache
    in MiB per sample.
    Within each pruning rate, bold and underlined values indicate the best and second-best distinct results, respectively.
    Metrics with identical values across all settings in a group are unmarked.}
    \label{tab:supp_raba_temperature}

    \begin{tabular*}{\textwidth}{@{\extracolsep{\fill}}l*{8}{c}@{}}
        \toprule
        \multirow{2}{*}{$\tau$}
        & \multicolumn{4}{c}{\textbf{MVTec AD}}
        & \multicolumn{4}{c}{\textbf{MMAD}} \\
        \cmidrule(lr){2-5}\cmidrule(lr){6-9}
        & ACC $\uparrow$ & BACC $\uparrow$ & F1 $\uparrow$ & KV Cache $\downarrow$
        & ACC $\uparrow$ & BACC $\uparrow$ & F1 $\uparrow$ & KV Cache $\downarrow$ \\
        \midrule
        \rowcolor{pruninggray}
        \multicolumn{9}{c}{\textit{Pruning rate: 50\%}} \\
        0.01
        & 90.49 & 85.61 & 93.66 & 134.49
        & 62.09 & 68.36 & 58.82 & 139.44 \\
        0.02
        & 90.49 & 85.67 & 93.65 & 134.49
        & 61.97 & 68.23 & 58.72 & 139.44 \\
        0.05
        & \underline{90.61} & 85.82 & \underline{93.73} & 134.49
        & \textbf{62.31} & \underline{68.59} & \textbf{59.10} & 139.44 \\
        0.10
        & \textbf{90.72} & \textbf{86.17} & \textbf{93.79} & 134.49
        & 62.12 & 68.43 & 58.80 & 139.44 \\
        0.20
        & 90.55 & \underline{85.85} & 93.68 & 134.49
        & \underline{62.25} & \textbf{68.60} & \underline{58.88} & 139.44 \\
        \midrule
        \rowcolor{pruninggray}
        \multicolumn{9}{c}{\textit{Pruning rate: 70\%}} \\
        0.01
        & 90.72 & 86.77 & 93.75 & 75.81
        & 61.94 & \textbf{68.46} & 58.49 & 78.73 \\
        0.02
        & \underline{90.84} & 86.84 & \underline{93.82} & 75.81
        & 61.99 & 68.30 & 58.51 & 78.73 \\
        0.05
        & \textbf{91.01} & \textbf{87.24} & \textbf{93.94} & 75.81
        & \textbf{62.02} & \underline{68.38} & \textbf{58.60} & 78.73 \\
        0.10
        & 90.69 & 86.73 & 93.74 & 75.81
        & \underline{62.00} & 68.27 & \underline{58.56} & 78.73 \\
        0.20
        & 90.78 & \underline{86.95} & 93.78 & 75.81
        & 61.96 & 68.34 & 58.39 & 78.73 \\
        \midrule
        \rowcolor{pruninggray}
        \multicolumn{9}{c}{\textit{Pruning rate: 90\%}} \\
        0.01
        & \textbf{87.48} & 84.36 & 91.28 & 17.12
        & \underline{62.98} & 68.76 & 60.67 & 18.03 \\
        0.02
        & 87.30 & 84.23 & 91.26 & 17.12
        & 62.97 & \underline{68.80} & 60.69 & 18.03 \\
        0.05
        & \underline{87.42} & \textbf{84.51} & \textbf{91.33} & 17.12
        & \textbf{63.04} & \textbf{68.84} & \textbf{60.73} & 18.03 \\
        0.10
        & 87.36 & \underline{84.40} & 91.29 & 17.12
        & 62.90 & 68.62 & 60.67 & 18.03 \\
        0.20
        & 87.39 & 84.34 & \underline{91.31} & 17.12
        & 62.95 & 68.68 & \underline{60.71} & 18.03 \\
        \bottomrule
    \end{tabular*}
\end{table*}

\noindent\textbf{Sensitivity to the Minimum Crop Budget.}
Table~\ref{tab:supp_min_crop_budget} evaluates the minimum crop budget $k_{\min}\in\{0,2,4,8,16\}$ at three pruning rates.
For any fixed pruning rate, the ACC spread is at most 0.12 percentage points on MVTec AD and 0.24 points on MMAD.
BACC and F1 also vary only slightly, with a maximum spread of 0.37 percentage points across the evaluated settings.
These results indicate that classification performance is relatively insensitive to this parameter within the tested range.
The minimum budget reserves a small number of tokens for each crop before the remaining tokens are allocated adaptively.
Changing this floor therefore adjusts the distribution across crops without increasing the total retention budget, consistent with the identical KV cache usage within each pruning rate.
No single value is uniformly optimal: for example, $k_{\min}=0$ yields the highest ACC on MMAD at 90\% pruning.
We retain $k_{\min}=4$ as a small floor that provides minimum coverage for each crop while leaving most of the budget available for adaptive allocation, rather than as a setting that maximizes every reported metric.

\begin{table*}[!tb]
    \centering
    \caption{Ablation of the main components of AnomalyPruning at three pruning rates.
    ACC, BACC, and F1 are reported in percentages. Bold indicates the highest
    score in each column within a pruning rate.}
    \label{tab:supp_component_ablation}
    \vspace{-0.2cm}
    \small
    \setlength{\tabcolsep}{4pt}
    \renewcommand{\arraystretch}{1.08}
    \begin{tabular*}{\textwidth}{@{\extracolsep{\fill}}lcc*{6}{r}@{}}
        \toprule
        & & & \multicolumn{3}{c}{\textbf{MVTec AD}} & \multicolumn{3}{c}{\textbf{MMAD}} \\
        \cmidrule(lr){4-6}\cmidrule(l){7-9}
        Variant & RABA & ADTP
        & ACC $\uparrow$ & BACC $\uparrow$ & F1 $\uparrow$
        & ACC $\uparrow$ & BACC $\uparrow$ & F1 $\uparrow$ \\
        \midrule
        \rowcolor{pruninggray}
        \multicolumn{9}{c}{\textit{Pruning rate: 50\%}} \\
        Two-stage baseline & $\times$ & $\times$
        & 90.36 & 84.27  & 93.41 & 58.28 & 66.27 & 50.77\\
        + RABA & $\checkmark$ & $\times$
        & 90.51 & 85.59 & 93.67 & 58.56 & 66.43 & 51.38 \\
        + ADTP & $\times$ & $\checkmark$
        & 90.59 & 85.78 & 93.70 & 62.10 & 68.48 & 58.67 \\
        RABA + ADTP & $\checkmark$ & $\checkmark$
        & \textbf{90.61} & \textbf{85.82} & \textbf{93.73} & \textbf{62.31} & \textbf{68.59} & \textbf{59.10} \\
        \midrule
        \rowcolor{pruninggray}
                \multicolumn{9}{c}{\textit{Pruning rate: 70\%}} \\
        Two-stage baseline & $\times$ & $\times$
        & 90.37 & 86.95 & 93.39 & 52.37 & 61.78 & 38.87 \\
        + RABA & $\checkmark$ & $\times$
        & 90.43 & 86.98 & 93.43 & 53.08 & 62.55 & 39.26 \\
        + ADTP & $\times$ & $\checkmark$
        & 90.84 & 86.99 & 93.82 & 61.87 & 68.31 & 58.29 \\
        RABA + ADTP & $\checkmark$ & $\checkmark$
        & \textbf{91.01} & \textbf{87.24} & \textbf{93.94} & \textbf{62.02} & \textbf{68.38} & \textbf{58.60} \\
        \midrule
        \rowcolor{pruninggray}
        \multicolumn{9}{c}{\textit{Pruning rate: 90\%}} \\
        Two-stage baseline & $\times$ & $\times$
        & 81.10 & 84.02 & 85.51 & 40.84 & 52.65 & 10.43 \\
        + RABA & $\checkmark$ & $\times$
        & 81.16 & 84.13 & 85.55 & 41.08 & 52.84 & 11.12 \\
        + ADTP & $\times$ & $\checkmark$
        & 87.36 & 84.33 & 91.30 & 62.83 & 68.68 & 60.40 \\
        RABA + ADTP & $\checkmark$ & $\checkmark$
        & \textbf{87.42} & \textbf{84.51} & \textbf{91.33} & \textbf{63.04} & \textbf{68.84} & \textbf{60.73} \\
        \bottomrule
    \end{tabular*}
\end{table*}
 
\begin{table*}[!tb]
    \centering
    \caption{Ablation of branch depth $J$ on MVTec AD with attachment layer
    $s=2$. ACC, BACC, and F1 are reported in percentages.
    Bold marks the selected depth ($J=3$).}
            
    \label{tab:supp_branch_depth}
    \vspace{-0.2cm}
    \small
    \setlength{\tabcolsep}{3pt}
    \renewcommand{\arraystretch}{1.08}
    \begin{tabular*}{\textwidth}{@{\extracolsep{\fill}}c*{9}{r}@{}}
        \toprule
        & \multicolumn{3}{c}{50\% pruning}
        & \multicolumn{3}{c}{70\% pruning}
        & \multicolumn{3}{c}{90\% pruning} \\
        \cmidrule(lr){2-4}\cmidrule(lr){5-7}\cmidrule(l){8-10}
        $J$
        & ACC $\uparrow$ & BACC $\uparrow$ & F1 $\uparrow$
        & ACC $\uparrow$ & BACC $\uparrow$ & F1 $\uparrow$
        & ACC $\uparrow$ & BACC $\uparrow$ & F1 $\uparrow$ \\
        \midrule
        1 & 90.49 & 85.61 & 93.66 & 90.89 & 87.03 & 93.86 & 87.21 & 84.18 & 91.00 \\
        2 & 90.51 & 85.72 & 93.68 & 90.72 & 86.77 & 93.75 & 87.38 & 84.37 & 91.12 \\
        \textbf{3}
        & \textbf{90.61} & \textbf{85.82} & \textbf{93.73}
        & \textbf{91.01} & \textbf{87.24} & \textbf{93.94}
        & \textbf{87.42} & \textbf{84.51} & \textbf{91.33} \\
        4 & 90.32 & 85.49 & 93.53 & 90.78 & 86.88 & 93.78 & 87.21 & 84.25 & 90.99 \\
        \bottomrule
    \end{tabular*}
        \vspace{-0.4cm}
\end{table*}

\noindent\textbf{Sensitivity to the Allocation Temperature.}
Table~\ref{tab:supp_raba_temperature} examines the allocation temperature $\tau\in\{0.01,0.02,0.05,0.10,0.20\}$.
For any fixed pruning rate, ACC varies by at most 0.32 percentage points on MVTec AD and 0.34 points on MMAD.
At 90\% pruning, the corresponding spreads are only 0.18 and 0.14 points, showing that the allocation remains effective even when the available token budget is small.
The temperature controls the concentration of crop importance weights: smaller values favor crops with lower estimated redundancy more strongly, whereas larger values yield a more even distribution.
This transformation preserves the ranking induced by redundancy scores and leaves the total budget unchanged, which helps explain why the tested values yield similar aggregate performance.
The identical KV cache usage within each pruning rate further confirms that this ablation changes budget allocation rather than the overall compression level.
We use $\tau=0.05$ as a consistent default across datasets and pruning rates.
Although individual metrics favor other values, the small differences suggest that the method does not require precise tuning of the allocation temperature within the evaluated range.

\noindent\textbf{Effectiveness of RABA and ADTP across Pruning Rates.}
Table~\ref{tab:supp_component_ablation} supplements the component ablation in Table~2 of the main paper with results at 50\%, 70\%, and 90\% pruning.
Combining RABA and ADTP achieves the highest ACC, BACC, and F1 on both datasets across all three rates.
ADTP accounts for the larger improvement, especially under aggressive pruning: at 90\% pruning, ADTP alone improves MMAD ACC and F1 over the two-stage baseline by 21.99 and 49.97 percentage points, respectively.
Adding RABA further improves these metrics by 0.21 and 0.33 points.
The same complementary behavior is observed at the other pruning rates, where the full framework consistently outperforms either component alone.
RABA acts before the LLM by allocating retention budgets according to visual redundancy, whereas ADTP guides the subsequent selection using predicted task-relevant attention.
Their combination addresses different sources of information loss: insufficient allocation to informative crops and inaccurate ranking during early in-LLM pruning.
The results support retaining both components, while indicating that attention distillation contributes most of the measured improvement over the baseline, particularly when the pruning budget is restrictive.

\begin{table*}[!tb]
    \centering
    \caption{Ablation of attachment layer $s$ on MVTec AD with branch depth
    $J=3$. ACC and BACC are reported in percentages and latency in milliseconds.
    For each pruning rate, bold and underlined values indicate the best and second-best distinct results, respectively. A dash indicates that the target
    pruning rate is infeasible under the pruning budget.}
    \label{tab:supp_attachment_layer}
    \vspace{-0.2cm}
    \small
    \setlength{\tabcolsep}{3pt}
    \renewcommand{\arraystretch}{1.08}
    \begin{tabular*}{\textwidth}{@{\extracolsep{\fill}}c*{9}{r}@{}}
        \toprule
        & \multicolumn{3}{c}{50\% pruning}
        & \multicolumn{3}{c}{70\% pruning}
        & \multicolumn{3}{c}{90\% pruning} \\
        \cmidrule(lr){2-4}\cmidrule(lr){5-7}\cmidrule(l){8-10}
        $s$
        & ACC $\uparrow$ & BACC $\uparrow$ & Latency $\downarrow$
        & ACC $\uparrow$ & BACC $\uparrow$ & Latency $\downarrow$
        & ACC $\uparrow$ & BACC $\uparrow$ & Latency $\downarrow$ \\
        \midrule
        1 & 90.11 & 84.95 & \textbf{387.57} & \underline{90.96} & 87.13 & \underline{296} & \underline{87.12} & \underline{84.37} & \textbf{212.78} \\
        \textbf{2}
        & \textbf{90.43} & \textbf{85.57} & \underline{388.59}
        & \textbf{91.01} & \underline{87.24} & \textbf{295}
        & \textbf{87.48} & \textbf{84.62} & \underline{216.65}\\
        3 & \underline{90.34} & \underline{85.45} & 389.94 & 90.95 & \textbf{87.47} & 303 & 83.65 & 81.93 & 223.25 \\
        4 & 90.05 & 84.91 & 400.40 & \textbf{91.01} & 87.13 & 306 & -- & -- & -- \\
        \bottomrule
    \end{tabular*}
\end{table*}
\begin{figure*}[!t]
    \centering
  \includegraphics[width=\linewidth]{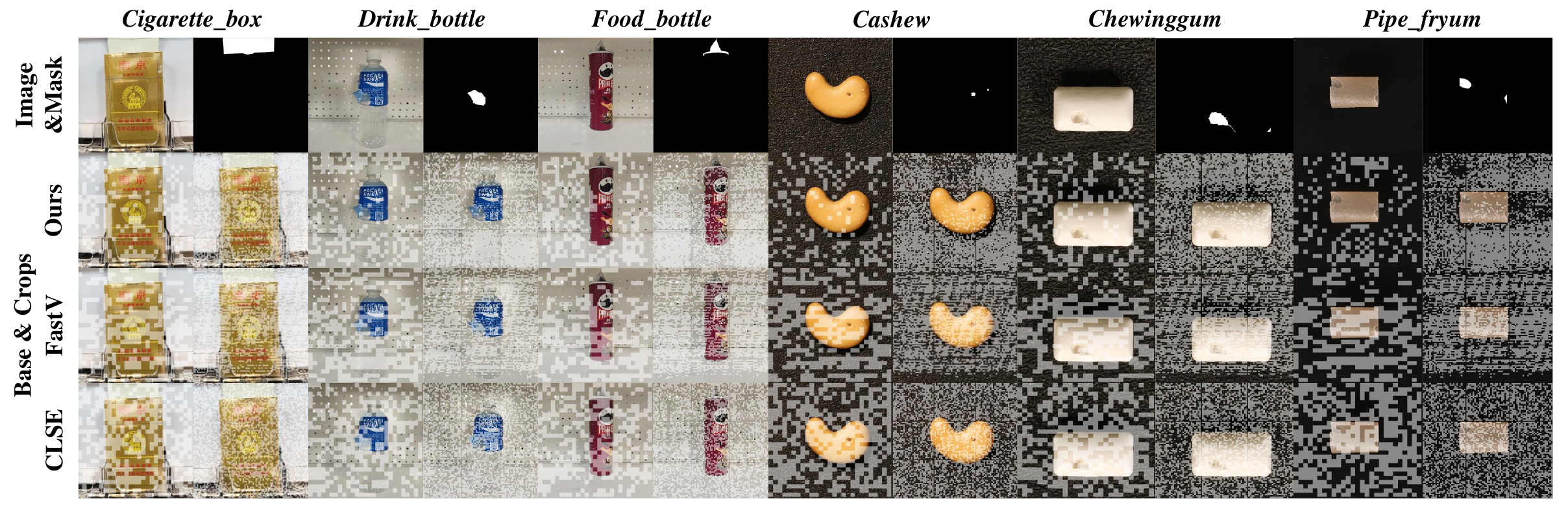} 
     \vspace{-0.7cm}
\caption{Visualization of token pruning on MMAD with AnomalyPruning, FastV, and CLSE. The top row shows input images and ground-truth anomaly masks. In the remaining rows, each pair shows retained tokens in the base image (left) and local crops (right). Gray regions indicate tokens removed at a pruning ratio of 50\%.}

    \label{Figure8}
       \vspace{-0.4cm}
\end{figure*}

\noindent\textbf{Effect of Branch Depth across Pruning Rates.}
Table~\ref{tab:supp_branch_depth} supplements the branch-depth ablation in Table~3 of the main paper with results across three pruning rates, fixing the attachment layer at $s=2$.
Performance remains relatively stable over $J\in\{1,2,3,4\}$, with ACC varying by 0.29, 0.29, and 0.21 percentage points at 50\%, 70\%, and 90\% pruning, respectively.
Nevertheless, $J=3$ consistently achieves the highest ACC, BACC, and F1 across all three rates.
At 90\% pruning, for example, increasing the depth from one to three blocks raises ACC from 87.21\% to 87.42\% and F1 from 91.00\% to 91.33\%.
The additional blocks allow further processing of shallow representations before attention prediction, which is consistent with the observed improvement.
However, performance does not increase monotonically with depth, and a fourth block provides no further gain in any of the reported metrics.
These results support three blocks as sufficient for the evaluated attention prediction task.
We therefore retain $J=3$ as the default rather than increasing branch depth without a corresponding improvement in classification performance.

\noindent\textbf{Effect of Attachment Layer across Pruning Rates.}
Table~\ref{tab:supp_attachment_layer} supplements the attachment-layer ablation in Table~4 of the main paper with results across three pruning rates, fixing the branch depth at $J=3$.
Setting $s=2$ achieves the highest or joint-highest ACC across all three rates and the lowest latency at 70\% pruning.
Compared with $s=1$, it improves ACC by 0.32 and 0.36 percentage points at 50\% and 90\% pruning, with latency increases of 1.02 and 3.87~ms, respectively.
This comparison supports allowing some additional interaction in the backbone before predicting attention, while still performing pruning at a shallow LLM layer.
Moving the branch deeper does not consistently improve the trade-off.
Although $s=3$ achieves higher BACC at 70\% pruning, latency increases from 295 to 303~ms; at 90\% pruning, both ACC and BACC fall below those at $s=2$.
Moreover, $s=4$ cannot satisfy the 90\% pruning budget under the evaluated setting.
Thus, later attachment is neither uniformly more accurate nor equally efficient.
The selected layer $s=2$ provides a favorable balance between classification performance, inference latency, and feasibility at aggressive pruning rates.

\noindent\textbf{Additional Qualitative Results on MMAD.}
Figure~\ref{Figure8} supplements the qualitative comparison on MVTec AD with additional examples from MMAD at a 50\% pruning ratio.
AnomalyPruning preserves visual evidence around the annotated anomalies in packaging and bottle images, as well as small localized defects in Cashew, Chewinggum, and Pipe\_fryum.
In the base images, retained tokens preserve the affected object regions and the surrounding visual context.
The local crops complement this representation by retaining finer details around the annotated anomalies.
Compared with FastV, which exhibits pronounced band-like pruning in several base images, our method retains more continuous coverage of the anomalous regions.
CLSE also removes portions of these regions, whereas AnomalyPruning better preserves their local details while compressing the surrounding background.
These retention patterns are consistent with the complementary roles of adaptive crop budget allocation and task-relevant token selection.
The additional examples provide further qualitative evidence that the anomaly-preserving behavior observed on MVTec AD extends to the MMAD samples.
\clearpage